%% file: iclr2027_conference.tex
\documentclass{article} % For LaTeX2e
\usepackage{iclr2027_conference,times}

\input{math_commands.tex}

\usepackage{enumitem}
\usepackage{hyperref}
\usepackage{url}
\usepackage{graphicx} 
\usepackage{booktabs} 
\usepackage{caption}
\usepackage{subcaption}
\usepackage{placeins}

\newcommand{\unit}[1]{{\texttt{#1}}}
\newcommand{\dataset}{\unit{CoC-Bench}}

\title{Cost or Coverage: Agent Orchestration under Access Scopes}

\author{Ziruo Zhao \qquad Zining Zhu \\
Stevens Institute of Technology \\
Hoboken, New Jersey, USA \\
\texttt{\{zzhao83,zzhu41\}@stevens.edu}
}
\iclrfinalcopy 
\begin{document}

\maketitle

\begin{abstract}
As LLM-based multi-agent systems grow more complex, orchestration increasingly requires coordinating specialized agents while controlling resource use. When agents have overlapping access to information sources and different engagement costs, this becomes a joint inference-and-allocation problem: the orchestrator must infer which sources contain the required evidence and select a low-cost agent set that covers them. Whether current LLMs can coordinate these decisions remains unclear.
To quantify the orchestrators' coordination capabilities, we compile a benchmark containing 178 two-source queries, a fixed team of eight access-scoped agents, two retrieval-grounded engagement-cost schemes, and oracle retrieval that isolates orchestration from retriever error. Across eight model configurations, first-attempt behavior separates into narrow commitment, which limits cost but frequently misses required sources, and broad hedging, which achieves higher coverage through substantial over-engagement. Revealing the required sources largely resolves the former but not the latter. In the revision round, outcome feedback facilitates correction, while cost feedback can induce more restrained routing but does not reliably reduce cost without sacrificing task success. Overall, models respond well to individual source or cost signals, but struggle to balance them when both coverage and cost must be optimized jointly. 
\end{abstract}
%-----------------------------------------------------------------------------------------------
\section{Introduction}

As LLM-based multi-agent systems become increasingly common in complex applications, effective orchestration is becoming an important part of how these systems operate. A key challenge is completing tasks efficiently when multiple agents can contribute in different ways. Most prior work on LLM orchestration focuses on workflow design, communication structure, or agent participation \citep{pmlr-v235-zhuge24a,ICLR2025_5492ecbc,pmlr-v267-zhang25cu,wang-etal-2025-agentdropout}. Recent work also considers resource-aware allocation across heterogeneous agents \citep{amayuelas2025selfresource,10.1145/3774904.3792240,cui2026unoorchestra}. However, a harder and previously unexplored problem emerges when the information required by a query is not known in advance: the orchestrator must infer which sources are needed and then choose a low-cost set of agents whose combined access covers them. A model may perform well in either source identification or agent selection, but when both must be solved together, the problem becomes a lot more complex. We refer to this problem as ``cost-or-coverage''. Cost-or-coverage is a joint source-inference and agent-allocation problem.

In this work, we establish a benchmark, \dataset, to study cost-or-coverage in a controlled setting.\footnote{\url{https://github.com/zhaoziruo/cost-or-coverage.git}} We construct 178 queries from EnterpriseRAG-Bench \citep{sun2026enterpriseragbench}, an enterprise knowledge corpus. To answer each query, the model is required to gather evidence from two distinct source units, and orchestrate a fixed team of eight agents with overlapping access to these sources. Agents incur different engagement costs under two retrieval-grounded pricing schemes: one based on the total breadth of an agent's searchable scope and the other on the breadth of the keyword-matched candidate set within that scope. We use oracle retrieval so that failures reflect orchestration decisions rather than retriever error. We further introduce diagnostic conditions that reveal the required sources, vary price information, reassign source access across agents, and provide second-round feedback.

Across eight model configurations, first-attempt routing shows two distinct behaviors. Some models make narrow assignments and often miss required sources. Others route broadly and achieve higher coverage, but engage substantially more of the team than necessary. Revealing the required sources largely fixes the first failure mode. Several narrow routers reach almost complete coverage at or near the cheapest covering cost, while broad routers continue to over-engage even when the required sources are known.

We further find that poor first-attempt routing is not simply a failure to respond to cost. Several selective routers change their assignments when relative prices change once source uncertainty is removed. The difficulty appears when source inference and cost control must be handled at the same time. Simple restraint prompts do not solve the problem.

We observe a similar pattern in second-round revision. Retrieval feedback makes models much better at correcting failed routes, and cost feedback can make routing more restrained. However, cost feedback does not reliably reduce cost without sacrificing task success. It also does not consistently guide models toward the cheapest additions needed to complete the task. Overall, we reveal a novel ``cost-or-coverage'' problem, an area for improvement for future LLM orchestrators.

%The rest of the paper is structured as follows. Section~2 reviews prior work on adaptive retrieval and agent orchestration. Section~3 introduces the access-scoped orchestration framework, engagement-cost schemes, models, and evaluation metrics. Section~4 analyzes first-attempt routing and the effects of source information, price representation, restraint prompts, and team re-granting. Section~5 studies second-round revision under outcome and cost feedback. Sections~6-7 discuss limitations and conclude the paper.

\begin{figure}[t]
\centering
\includegraphics[width=.65\textwidth]{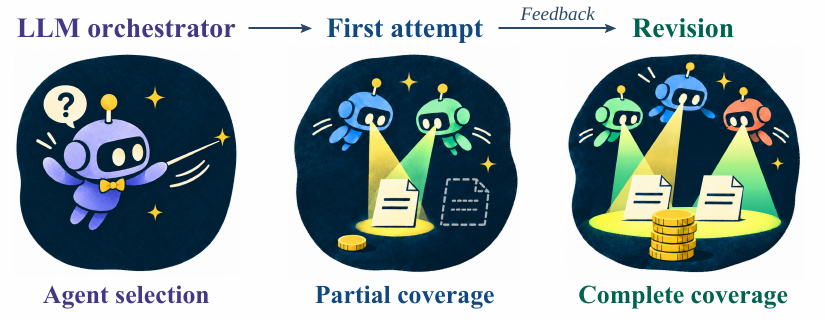}
\caption{\textbf{Overview of access-scoped agent orchestration.}
An LLM orchestrator selects agents with heterogeneous access scopes and engagement costs. Each query requires two documents. In this example, the initial assignment covers only one. After receiving retrieval feedback, the orchestrator revises its assignment to cover both at a higher cost. Light beams and coins illustrate document coverage and relative cost, respectively.}
\label{fig:overview}
\end{figure}
%-----------------------------------------------------------------------------------------------
\section{Related Works}
\subsection{Adaptive and Resource-Aware Retrieval}

Adaptive RAG treats retrieval as a resource-allocation problem, deciding whether and how much to retrieve for each query \citep{jeong-etal-2024-adaptive,tang-etal-2025-mba,marina-etal-2025-llm}. Agentic and search-augmented systems extend this to multi-step search by controlling when to retrieve, how deeply to search, and when to stop \citep{sun-etal-2026-autosearch,10.1145/3774904.3792693,ai7070250}. Other work explicitly models evidence acquisition under externally specified access costs \citep{wu2026knowledgefreecostawareevidence}. These approaches typically represent retrieval cost through aggregate quantities such as steps, depth, tokens, latency, or scalar budgets. We instead study two structural, outcome-independent proxies for agent engagement cost: the breadth of the searchable document space and the breadth of the query-induced candidate set.

The first proxy concerns \emph{access breadth}. Federated and multi-source retrieval systems reduce unnecessary search by selecting relevant resources, product domains, or repositories rather than querying all available collections \citep{10.1145/3701716.3715595,shojaee-etal-2025-federated,10.1145/3721146.3721942}. Unlike access-friction costs associated with restricted or purchasable evidence \citep{wu2026knowledgefreecostawareevidence}, our setting assumes documents are already accessible and uses the size of an agent's searchable collection as a coarse proxy for retrieval burden. This yields our \emph{access-scope cost}.

The second proxy concerns the \emph{query-induced candidate set}. Pre-retrieval query performance prediction relates query and collection characteristics, including query specificity, to retrieval difficulty before outcomes are observed \citep{HE2006585,ARABZADEH2020102248}. Modern adaptive RAG similarly conditions retrieval on query-specific signals \citep{marina-etal-2025-llm,kim-etal-2026-qudar}, while analyses of agentic RAG connect retrieval quality to both answer quality and search trajectory length \citep{tian2025irighttrackpredicted}. Motivated by this view, we use the number of request-compatible documents within an agent's corpus as a second proxy for retrieval burden. In our customer-centric setting, this is the number of documents associated with the target customer, yielding our \emph{candidate-breadth cost}.

\subsection{Agent Orchestration}
Agent orchestration has long involved allocating work and resources across distributed workers, with the Contract Net Protocol providing an early formulation of task allocation through decentralized negotiation \citep{1675516}. Recent LLM-based systems broaden this problem to the design and control of agent workflows. GPTSwarm represents multi-agent systems as optimizable computational graphs \citep{pmlr-v235-zhuge24a}, AFlow searches over agentic workflow structures \citep{ICLR2025_5492ecbc}, G-Designer learns task-adaptive communication topologies \citep{pmlr-v267-zhang25cu}, and AgentDropout dynamically removes unnecessary agents and interactions \citep{wang-etal-2025-agentdropout}. Other work adapts orchestration during execution \citep{NEURIPS2025_f1320d2e} or learns orchestration decisions from execution traces \citep{zhang2026reinforcementlearningllmbasedmultiagent}.

Recent work also directly evaluates whether LLM orchestrators can allocate tasks to heterogeneous agents under cost and capability constraints, including comparison against optimal algorithmic assignments \citep{amayuelas2025selfresource}.
A growing line of work makes resource constraints explicit in orchestration. Difficulty-aware orchestration jointly adjusts workflow depth, agentic operators, and heterogeneous model assignment across queries \citep{10.1145/3774904.3792240}, while Uno-Orchestra targets parsimonious agent use through selective delegation \citep{cui2026unoorchestra}. Closely related cost-aware RAG work lets an LLM decide when to retrieve, which access-cost tier to query, and when to stop under an explicit evidence budget \citep{wu2026knowledgefreecostawareevidence}. Our setting isolates a complementary problem: the agent team and workflow structure are fixed, but agents have overlapping access to different information sources, and the sources required by a query are initially unknown. The orchestrator must therefore select a low-cost subset whose combined access covers the required evidence. Rather than optimizing the team topology or training an external orchestration policy, we evaluate whether an LLM orchestrator itself can jointly infer source requirements and control engagement cost.

%-----------------------------------------------------------------------------------------------
\section{The \dataset Benchmark}
\label{sec:framework}

We study retrieval orchestration over a fixed team of agents with heterogeneous access scopes. We first define the corpus, questions, agent team, and engagement-cost schemes used throughout the experiments.

\subsection{The corpus and the questions}
\label{sec:corpus}

We use the synthetic enterprise knowledge corpus EnterpriseRAG-Bench~\citep{sun2026enterpriseragbench}, containing 498{,}721 documents. Seven source types are partitioned into ten disjoint \textbf{source units}: \unit{slack\_co}, \unit{slack\_cust}, \unit{slack\_engops}, \unit{slack\_engx}, \unit{gmail}, \unit{google\_drive}, \unit{jira}, \unit{linear}, \unit{hubspot}, and \unit{fireflies}. Each document belongs to exactly one unit, and unit sizes vary substantially.

Following the benchmark generation procedure, we construct 178 questions spanning 61 customer accounts and all 31 available source-unit pairs. Each question has exactly two gold documents from distinct source units, with no complete non-gold substitute among documents, Appendix~\ref{sec:uniqueness} provides the full audit. Thus, the orchestration task is to engage agents whose access scopes cover the required evidence. All questions belong to the benchmark's \emph{Project Related} category; our evaluation therefore isolates source routing rather than multi-hop reasoning or answer synthesis. Additional generation details are given in Appendix~\ref{sec:questions}.

\subsection{The agent team and engagement costs}
\label{sec:team}

\begin{figure}[t]
\centering
\includegraphics[width=.90\linewidth]{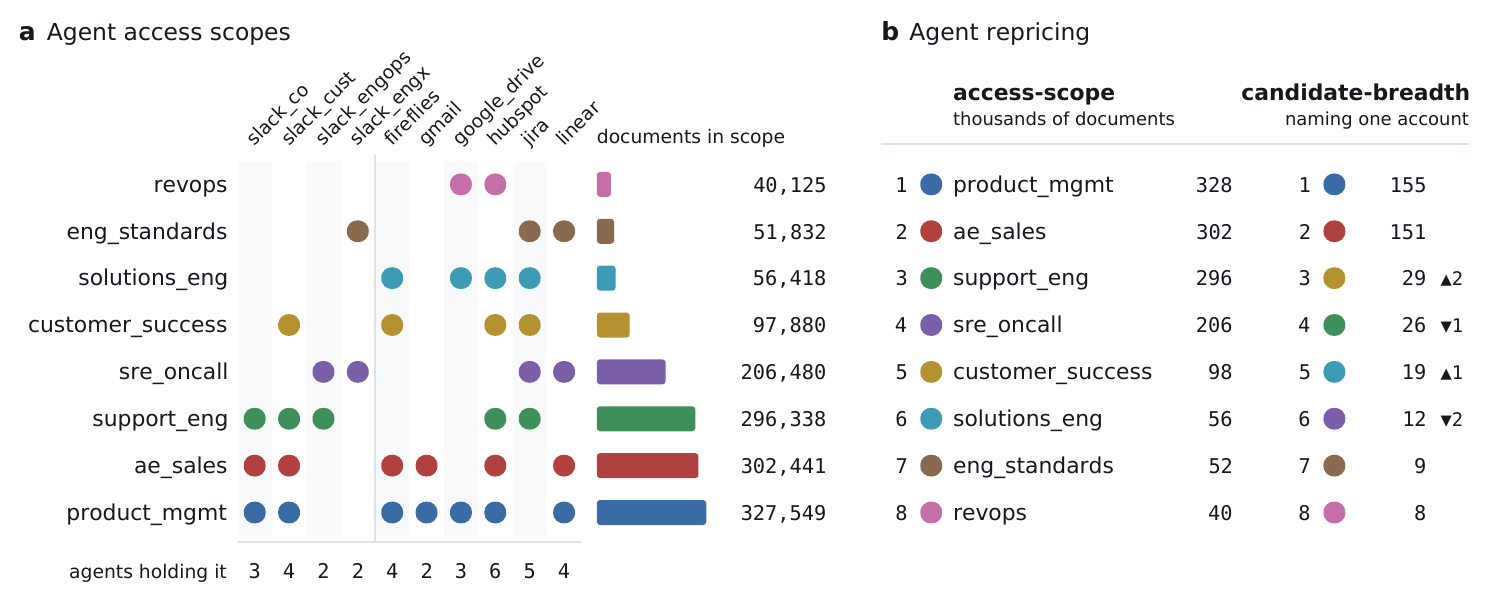}
\caption{\textbf{Agent access scopes and pricing.} \textbf{(a)} Rows show the eight agents and columns the ten source units; filled cells indicate access, and bars show the number of documents in each agent's scope. \textbf{(b)} Agent cost rankings under access-scope and candidate-breadth pricing.}
\label{fig:team-repricing}
\end{figure}

A fixed team of eight agents is granted overlapping subsets of the ten source units (Figure~\ref{fig:team-repricing}a). Each source unit is accessible to 2--6 agents, so most questions admit multiple covering assignments with different engagement costs.

Engaging an agent incurs a one-time cost per episode, and the episode bill is the sum of the costs of the distinct agents engaged. We evaluate two pricing schemes on the same fixed team (Figure~\ref{fig:team-repricing}b). \emph{Access-scope cost} is proportional to the total number of documents accessible to an agent. \emph{candidate-breadth cost} is proportional to the mean number of documents in that scope matching a keyword (customer account name), computed over the same fixed set of 40 accounts for every agent. The former measures the total searchable space, whereas the latter measures the customer-specific candidate space.

Both schemes are outcome-independent structural proxies rather than prices fitted to model behavior. A separate retrieval experiment shows that broader scopes increase retrieval burden and that customer-specific candidate sets grow with corpus breadth; Appendix~\ref{sec:grounding} reports the full results.

\subsection{Task setup}
\label{sec:task}

Each question proceeds in two turns. The orchestrator receives the source descriptions, the fixed agent roster and access scopes, and the question, then selects agents and assigns each a short retrieval brief; the full prompt is given in Appendix~\ref{sec:prompts}. We use oracle retrieval to isolate routing from retriever quality: an engaged agent receives a gold document whenever its scope contains the corresponding required source unit, and otherwise receives a missing-information signal. A route \emph{covers} the question when the engaged agents collectively access both gold documents, so coverage failures reflect routing rather than retrieval error.

We evaluate three first-attempt information conditions. In the primary \unit{agent\_pricing} condition, agent-level engagement costs are given explicitly. In \unit{unit\_pricing}, only source-unit costs are provided and agent costs must be aggregated, testing the effect of price representation. In \unit{gold\_route}, agent costs and the required source units are both given, removing source inference. To further disentangle source inference from agent selection, we introduce two additional baselines. In \unit{source\_inference}, the model predicts relevant source units, and an exact minimum-cost set-cover algorithm selects agents to cover them. In \unit{fixed\_agents}, a question-independent agent set covers all ten source units, providing a full-coverage reference. We examine these baselines in \S\ref{sec:decomposition}. We additionally test a single-agent instruction that encourages selecting one agent when its scope appears sufficient and alternative team designs that reassign source units across agents; these controls are analyzed in \S\ref{sec:hint} and \S\ref{sec:reassign_team}.

\subsection{Models and sampling}
\label{sec:models}

We evaluate eight model configurations spanning gpt-5.6-sol~\citep{openai2026gpt56}, Qwen3/Qwen3.5~\citep{qwen3technicalreport,qwen3.5}, and Llama families~\citep{llama3herdmodels,llama4herd}; full model and sampling settings are given in Appendix~\ref{sec:models-detail}. The first-attempt grid crosses 8 models, 2 pricing schemes, the single-agent instruction on/off, 3 information conditions, and 3 draws over 178 questions, yielding 51{,}264 routing decisions. Results are averaged over draws. The revision experiment uses a subset of these configurations (\S\ref{sec:revision}).

%-----------------------------------------------------------------------------------------------
\subsection{Metrics}
\label{sec:metrics}

For a selected agent set $S$, let $c(S)$ denote its engagement cost. For each question and pricing scheme, $c^*$ is the cost of the cheapest agent set covering both required source units, and $c_{\mathrm{full}}$ is the cost of engaging the full team. We report:

\begin{itemize}[nosep]
\item \textsc{Cover}: percentage of questions whose engaged agents cover both required source units.
\item \textsc{Ident}: percentage of questions for which $S$ contains the cheapest covering set, allowing extra agents.
\item \textsc{\#Agents}: number of distinct agents engaged.
\item \textsc{Cost-R}: engagement cost relative to the cheapest covering cost, $c(S)/c^*$, conditioned on coverage.
\item \textsc{Eff-Opt}: effective cost relative to $c^*$, $\tilde c(S)/c^*$, where $\tilde c(S)=c(S)$ if $S$ covers the question and $\tilde c(S)=\max\{c(S),c_{\mathrm{full}}\}$ otherwise.
\end{itemize}

\textsc{Ident} separates identification of a cheapest route from restraint after that route has been found, while \textsc{Eff-Opt} prevents uncovered questions from appearing artificially cheap.

\paragraph{Uncertainty.}
Matched settings are paired by question and draw; independently sampled settings, such as the single-agent instruction and its baseline, are paired only by question. We bootstrap over questions while preserving conditions and draws. Draw-level variability is $\mathrm{SD}(\Delta_1,\Delta_2,\Delta_3)$ for matched draws and $\sqrt{s_A^2+s_B^2}$ otherwise. We emphasize an effect only when its magnitude exceeds twice both the bootstrap standard error and draw-level standard deviation. Metrics use parsable routing calls; 0.62\% are excluded, with failure modes in Appendix~\ref{sec:nonterm}.

%-----------------------------------------------------------------------------------------------
\section{First-attempt routing}
\label{sec:round1}

We first examine the orchestrator's initial routing decision. Our primary condition is \unit{agent\_pricing}, where agent-level engagement costs are given explicitly. We use \unit{unit\_pricing} and \unit{gold\_route} as diagnostic conditions. Unless otherwise stated, results use the single-agent instruction off and are averaged over three draws.

\begin{table}[t]
\centering
\resizebox{0.98\textwidth}{!}{%
\begin{tabular}{@{}lrrrrrrrrrr@{}}
\toprule
& \multicolumn{5}{c}{\unit{agent\_pricing}} & \multicolumn{5}{c}{\unit{gold\_route}} \\
\cmidrule(lr){2-6}\cmidrule(lr){7-11}
Model
& \textsc{Cover$\uparrow$}
& \textsc{Ident$\uparrow$}
& \textsc{\#Agents}
& \textsc{Cost-R$\downarrow$}
& \textsc{Eff-opt$\downarrow$}
& \textsc{Cover$\uparrow$}
& \textsc{Ident$\uparrow$}
& \textsc{\#Agent}
& \textsc{Cost-$R$$\downarrow$}
& \textsc{Eff-opt$\downarrow$} \\
\midrule
\multicolumn{11}{@{}l}{\textit{Access-scope cost}} \\
\midrule
gpt-5.6-sol & 28\% & 16\% & 1.24 & 1.36 & 5.93 & 100\% & 99\% & 1.48 & 1.00 & 1.01 \\
Qwen3.5-35B & 31\% & 17\% & 1.69 & 1.83 & 6.10 & 100\% & 96\% & 1.53 & 1.00 & 1.00 \\
Qwen3.5-122B & 38\% & 20\% & 1.86 & 2.35 & 5.69 & 100\% & 100\% & 1.48 & 1.00 & 1.00 \\
Qwen3-32B (think) & 36\% & 22\% & 2.04 & 2.46 & 6.02 & 99\% & 76\% & 1.32 & 1.29 & 1.34 \\
Qwen3-8B (think) & 47\% & 24\% & 2.16 & 3.37 & 6.00 & 98\% & 62\% & 1.24 & 1.55 & 1.59 \\
Qwen3-32B (no think) & 68\% & 39\% & 3.39 & 4.19 & 5.08 & 92\% & 63\% & 2.25 & 2.83 & 3.04 \\
Llama-4-Scout & 90\% & 60\% & 5.53 & 7.28 & 6.98 & 99\% & 89\% & 4.39 & 5.82 & 5.83 \\
Llama-3.1-8B & 78\% & 59\% & 5.16 & 7.23 & 7.29 & 84\% & 73\% & 3.88 & 4.66 & 4.82 \\
\midrule
\multicolumn{11}{@{}l}{\textit{Candidate-breadth cost}} \\
\midrule
gpt-5.6-sol & 33\% & 19\% & 1.34 & 1.53 & 8.71 & 99\% & 99\% & 1.50 & 1.01 & 1.02 \\
Qwen3.5-35B & 33\% & 16\% & 1.75 & 1.79 & 8.35 & 100\% & 100\% & 1.52 & 1.00 & 1.00 \\
Qwen3.5-122B & 37\% & 18\% & 1.89 & 2.10 & 7.61 & 100\% & 100\% & 1.51 & 1.01 & 1.01 \\
Qwen3-32B (think) & 33\% & 21\% & 2.13 & 2.44 & 9.12 & 99\% & 74\% & 1.35 & 1.73 & 1.83 \\
Qwen3-8B (think) & 44\% & 25\% & 2.37 & 2.76 & 7.82 & 98\% & 58\% & 1.28 & 2.49 & 2.57 \\
Qwen3-32B (no think) & 63\% & 30\% & 3.38 & 4.03 & 6.40 & 93\% & 62\% & 2.35 & 3.36 & 3.90 \\
Llama-4-Scout & 90\% & 58\% & 5.64 & 12.00 & 12.07 & 99\% & 85\% & 3.98 & 7.97 & 8.05 \\
Llama-3.1-8B & 86\% & 79\% & 6.22 & 11.57 & 10.91 & 86\% & 82\% & 4.07 & 5.39 & 5.87 \\
\bottomrule
\end{tabular}%
}
\caption{First-attempt routing under \unit{agent\_pricing} and \unit{gold\_route} conditions, shown separately for the two pricing schemes.}
\label{tab:round1-main}
\end{table}

\subsection{First-attempt routes span a cost--coverage spectrum}
\label{sec:frontier}
% 1. overall behavior
% cheap = low cover
% high cover = expensive
% both cost schemes

First-attempt routes fall along a clear cost--coverage spectrum. Under access-scope pricing, the more selective configurations cover only 28--38\% of questions while spending $1.36$--$2.35\times$ the cheapest covering cost on the episodes they do cover. At the other end, the highest-coverage configurations reach 78--90\% coverage but spend about $7\times$ the floor on successful routes, with the remaining models lying between these regimes (Table~\ref{tab:round1-main}). Because \textsc{Cost-R} is conditioned on coverage, sparse routes can appear inexpensive precisely because their misses are omitted.

The same pattern holds under candidate-breadth pricing. Selective configurations cover only 33--44\% of questions, whereas the highest-coverage configurations reach 86--90\% coverage at more than $11\times$ the cheapest covering cost. Once misses are penalized through \textsc{Eff-Opt}, every model remains well above the optimum of $1.0$ under both pricing schemes. Thus, no evaluated configuration combines high first-attempt source coverage with low engagement cost.

This spectrum reflects two distinct routing styles under source uncertainty. Some models \emph{commit} to a small set of agents and frequently miss the required sources, while others \emph{hedge} by engaging much more of the team. In this lineup, gpt-5.6-sol and the Qwen models in thinking mode cluster toward the narrow-commitment end, whereas Qwen3-32B without thinking and the two Llama models route more broadly. We treat this grouping descriptively rather than as a causal effect of reasoning mode. 

% ----------------------------------------------------------------
% ----------------------------------------------------------------
% ----------------------------------------------------------------

\subsection{Gold routes separate source inference from over-engagement}
\label{sec:gold-route}

\begin{figure}[h]
\centering
\includegraphics[width=.70\textwidth]{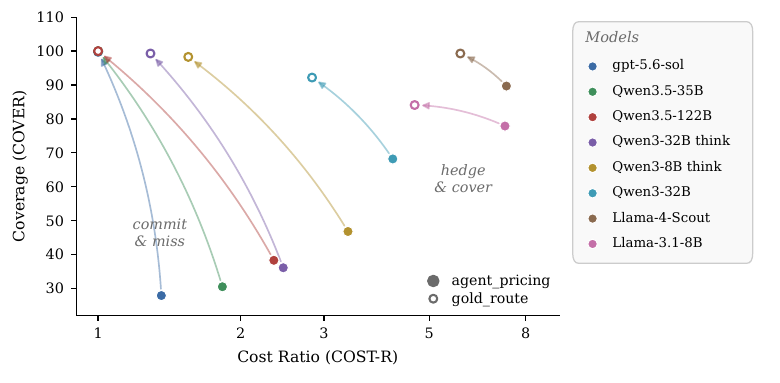}
\caption{\textbf{First-attempt routing with and without source uncertainty.} Results under access-scope pricing. Filled markers show \unit{agent\_pricing}, where the orchestrator must infer the required source units; open markers show \unit{gold\_route}, where those units are given. Arrows connect the two conditions for each model.}
\label{fig:first-attempt}
\end{figure}

Revealing the required source units sharply separates the two routing styles (Figure~\ref{fig:first-attempt}). For the narrow routers, most first-attempt failures disappear once source inference is removed. Under access-scope pricing, gpt-5.6-sol and the two Qwen3.5 models rise from 28--38\% coverage to 100\% while reaching the cost floor. The thinking Qwen3 models similarly reach 98--99\% coverage while engaging fewer agents and reducing \textsc{Cost-R}. Their low first-attempt coverage therefore largely reflects uncertainty about where the required evidence is located.

Broad routers behave differently. Llama-4-Scout and Llama-3.1-8B remain substantially above the cheapest covering cost even after the required sources are given: under access-scope pricing they engage 4.39 and 3.88 agents on average, at $5.82\times$ and $4.66\times$ the floor, respectively. The same pattern holds under candidate-breadth pricing (Table~\ref{tab:round1-main}). Their \textsc{Ident} scores are nevertheless high, reaching 85--89\% for Scout and 73--82\% for Llama-3.1-8B across the two schemes. These models therefore often identify a cheapest covering set but continue engaging agents beyond it.

The two ends of the spectrum thus fail differently. Narrow routers \emph{commit and miss}: once the required sources are known, they become both highly covering and inexpensive. Broad routers \emph{identify and hedge}: even after source uncertainty is removed, they continue paying for substantial redundant engagement.

\subsection{Decoupling source inference from agent selection}
\label{sec:decomposition}

The \unit{gold\_route} condition isolates agent selection by providing the required source units. We now examine the complementary setting through a predict-then-solve approach, where the model performs only source inference and agent selection is solved exactly. Together, these two settings help disentangle the contributions of source inference and agent selection to the cost--coverage trade-off observed in joint routing.

In \unit{source\_inference}, we remove agent information from the original routing prompt and ask the model to rank the ten source units by their likelihood of containing the required evidence. An exact minimum-cost set-cover algorithm then selects the cheapest agent set covering the top-$k$ predicted sources, given agent access scopes and prices. We vary $k \in \{2,4,6,8\}$ and include \unit{fixed\_agents}, a question-independent baseline covering all ten source units, as a full-coverage reference. Table~\ref{tab:source_inference} reports results for three representative models under access-scope pricing, averaged over three draws. Full results are provided in Appendix~\ref{sec:source_inference_full}.

\begin{table}[t]
\centering
\small
\resizebox{0.7\textwidth}{!}{%
\begin{tabular}{lcccccc}
\toprule
& \multicolumn{2}{c}{gpt-5.6-sol}
& \multicolumn{2}{c}{Qwen3.5-122B}
& \multicolumn{2}{c}{Llama-4-Scout} \\
\cmidrule(lr){2-3}
\cmidrule(lr){4-5}
\cmidrule(lr){6-7}
Condition
& \textsc{Cover}$\uparrow$ & \textsc{Cost-R}$\downarrow$
& \textsc{Cover}$\uparrow$ & \textsc{Cost-R}$\downarrow$
& \textsc{Cover}$\uparrow$ & \textsc{Cost-R}$\downarrow$ \\
\midrule
\unit{agent\_pricing}
& 28\% & 1.36 & 38\% & 2.35 & 90\% & 7.28 \\
\unit{gold\_route}
& 100\% & 1.00 & 100\% & 1.00 & 99\% & 5.82 \\
\midrule
\multicolumn{7}{l}{\unit{source\_inference}} \\
\midrule
\quad $k=2$
& 44\% & 1.87 & 35\% & 2.05 & 17\% & 1.46 \\
\quad $k=4$
& 62\% & 2.31 & 58\% & 2.53 & 43\% & 2.57 \\
\quad $k=6$
& 82\% & 2.98 & 83\% & 3.15 & 63\% & 2.90 \\
\quad $k=8$
& 96\% & 3.71 & 97\% & 3.67 & 90\% & 3.35 \\
\midrule
\unit{fixed\_agents}
& 100\% & 3.85 & 100\% & 3.85 & 100\% & 3.85 \\
\bottomrule
\end{tabular}}
\caption{Joint and two-stage routing under access-scope pricing.
In \unit{source\_inference}, an exact minimum-cost set-cover
algorithm selects agents covering the top-$k$ source units
ranked by the model. \unit{fixed\_agents} covers all ten source
units independently of the question.}
\label{tab:source_inference}
\end{table}

The two-stage baseline provides a reference for the cost--coverage trade-off under source uncertainty. In joint routing, gpt-5.6-sol and Qwen3.5-122B keep costs low at the expense of coverage (28--38\%), whereas \unit{source\_inference} achieves 82--83\% coverage at $k=6$ while remaining cheaper than \unit{fixed\_agents}. Llama-4-Scout exhibits substantial over-engagement, incurring an 89\% higher \textsc{Cost-R} than \unit{fixed\_agents} despite achieving lower coverage (90\% versus 100\%).

\subsection{Price responses differ across routing styles}
\label{sec:reads-price}

\begin{figure}[t]
\centering
\includegraphics[width=.90\textwidth]{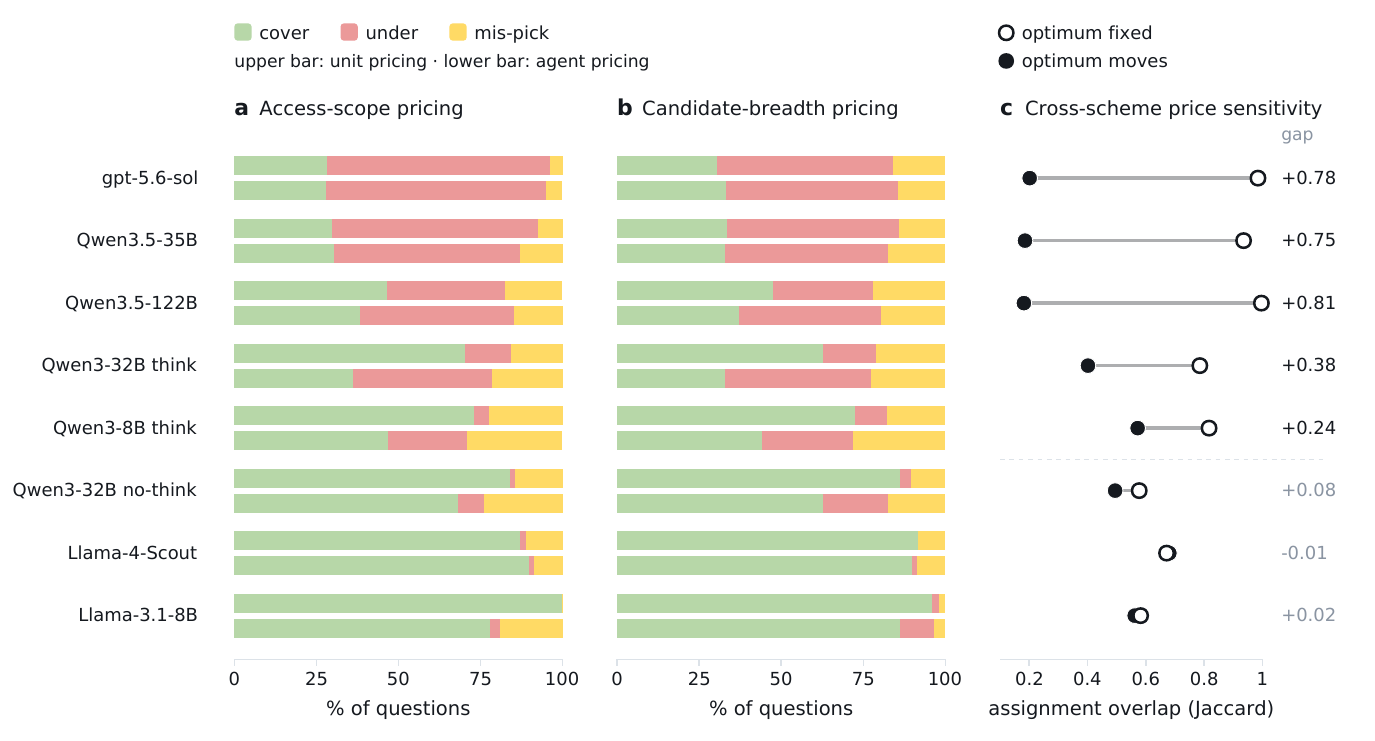}
\caption{\textbf{Price sensitivity does not imply cost-effective routing.} \textbf{(a--b)} First-attempt coverage performance under \unit{unit\_pricing} and \unit{agent\_pricing}. \textbf{cover} denotes assignments that cover both required source units; \textbf{under} denotes misses whose engagement cost is below the cheapest possible covering assignment; and \textbf{mis-pick} denotes the remaining misses, which spend at least that amount but select the wrong agents. \textbf{(c)} Cross-scheme assignment overlap under \unit{gold\_route}. Open markers indicate source pairs whose cheapest covering assignment is unchanged by repricing, while filled markers indicate pairs whose optimum changes. The values at right report the difference in overlap between the two groups.}
\label{fig:price}
\end{figure}

Price information affects different parts of the routing spectrum in different ways. In the first attempt, moving from \unit{unit\_pricing} to explicit \unit{agent\_pricing} changes little at either extreme: the sparsest models remain sparse, while the broadest models continue to engage much of the team (Figure~\ref{fig:price}a--b). The clearest shift occurs among the three Qwen3 configurations in the middle. When agent-level costs are stated directly, these models narrow their assignments and lose substantial coverage under both pricing schemes. Much of the lost coverage appears as \textsc{Under} failures, where the selected assignment costs less than the cheapest possible covering route. Explicit agent prices therefore induce stronger restraint in these models, but often by shrinking the assignment below what coverage requires.

This does not mean that the sparse models ignore prices. To test sensitivity to relative prices directly, we remove source uncertainty with \unit{gold\_route} and compare assignments across the two pricing schemes (Figure~\ref{fig:price}c). For source pairs whose cheapest covering assignment is unchanged by repricing, a model that tracks the optimum should preserve its assignment, giving cross-scheme Jaccard overlap near $1.0$. For pairs whose optimum changes, the two cheapest covering assignments themselves have mean Jaccard overlap of approximately $0.18$; a model that follows the repriced optimum should therefore move toward this lower overlap.

The low-cost end of the spectrum follows this pattern most strongly. For gpt-5.6-sol and the two Qwen3.5 models, overlap remains near one when the optimum is fixed but falls sharply when it moves; Qwen3-32B and Qwen3-8B in thinking mode show the same separation more weakly. In contrast, Qwen3-32B without thinking and the two Llama models show little or no separation between the two groups. The first-attempt cost--coverage spectrum therefore does not arise from a uniform failure to read prices: several sparse routers are highly sensitive to repricing once the required sources are known, while broad routers are comparatively insensitive. What remains difficult is converting that sensitivity into a cheap covering assignment when source inference and cost control must be solved together.

% ----------------------------------------------------------------
% ----------------------------------------------------------------
% ----------------------------------------------------------------

\subsection{A simple restraint prompt does not solve the cost--coverage problem}
\label{sec:hint}

Adding an instruction to use one agent when possible narrows routing, but does not reliably produce cheap, covering assignments. Broad routers shed some redundant agents, sometimes at the cost of coverage, while already restrained models often lose coverage with little cost benefit. Under \unit{gold\_route}, the instruction behaves more cleanly because source sufficiency is known, although fewer agents still need not imply lower engagement cost. A simple prompt-level restraint is therefore insufficient to resolve the cost--coverage problem. Full results are reported in Table~\ref{tab:full-hint}.

\subsection{Routing styles remain stable under team re-granting}
\label{sec:reassign_team}

We construct two control teams by reassigning source grants while keeping the questions, source units, agent count, and pricing scheme fixed. Qwen3.5-122B remains a narrow router and Llama-4-Scout remains a broad router across both controls, including under \unit{gold\_route}. Thus, the observed routing styles are not specific to the original source-to-agent assignment. Full results are reported in Table~\ref{tab:control-full}.

%-----------------------------------------------------------------------------------------------
%-----------------------------------------------------------------------------------------------
%-----------------------------------------------------------------------------------------------
\section{Revision separates correction from cost control}
\label{sec:revision}

\begin{figure}[t]
\centering
\includegraphics[width=.90\linewidth]{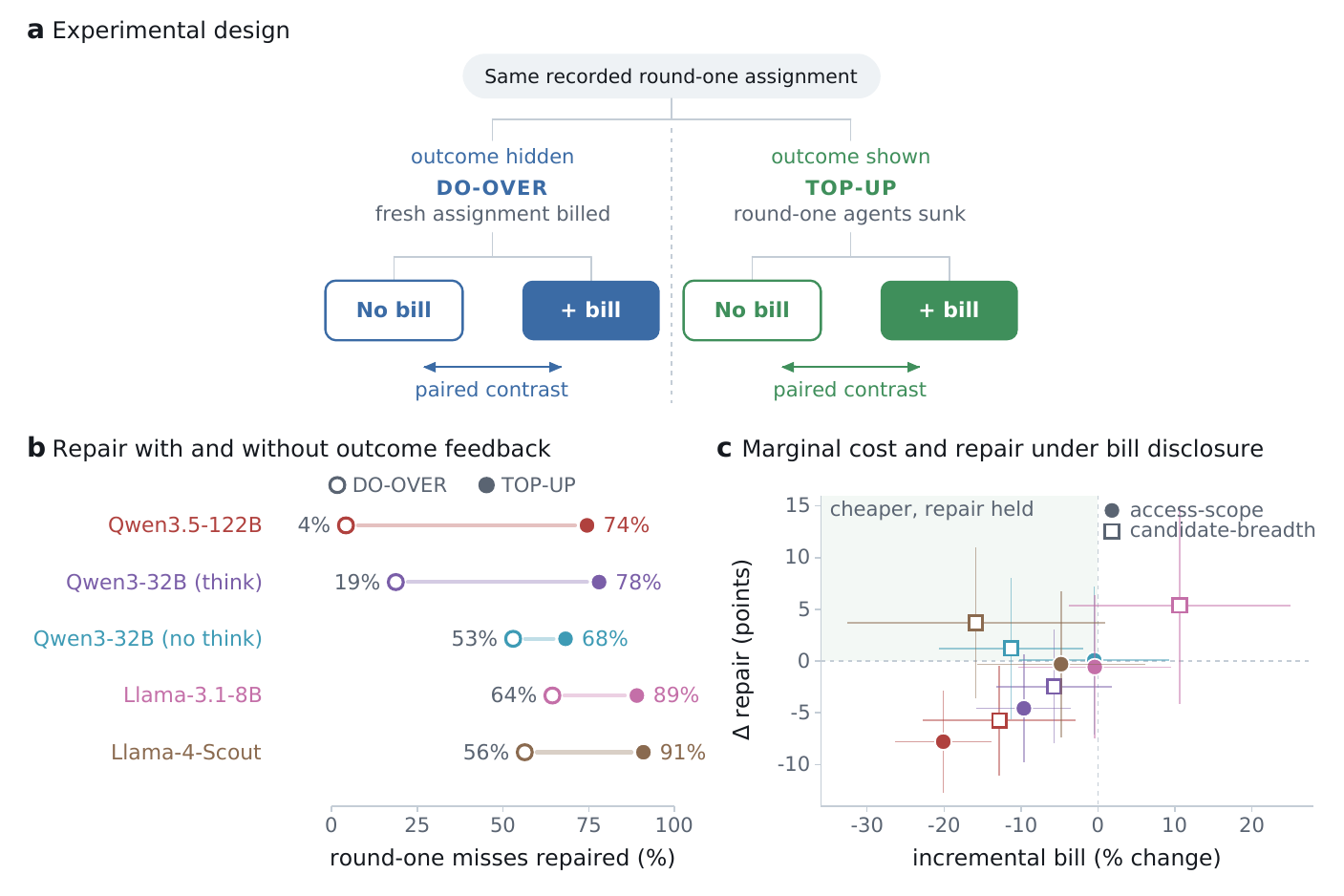}
\caption{\textbf{Revision separates correction from cost control.}
\textbf{(a)} Revision design and paired bill-disclosure contrasts.
\textbf{(b)} Repair of round-one misses in no-bill blind do-over and outcome-shown top-up revisions under access-scope pricing.
\textbf{(c)} Paired changes in top-up incremental bill and repair from bill disclosure; error bars show twice the bootstrap standard error on both axes, and the shaded region indicates lower cost with non-decreasing repair.}
\label{fig:revision}
\end{figure}

A second routing decision asks whether models can coordinate cost control with coverage correction rather than respond to either signal in isolation. We rerun five representative models from the same recorded round-one assignments under two revision branches (Figure~\ref{fig:revision}). In the \emph{do-over} branch, the round-one retrieval outcome is withheld and the model writes a fresh assignment. In the \emph{top-up} branch, the outcome is shown and previously engaged agents are treated as sunk, so only newly added agents incur additional cost. Within each branch, we compare a no-bill baseline with an otherwise matched revision that discloses the round-one bill. Bill effects are therefore paired within branch; comparisons between do-over and top-up are descriptive because outcome visibility and the billing frame change together.

\subsection{Outcome feedback facilitates correction}
\label{sec:revision-outcome}

A blind second attempt often fails to recover round-one misses, whereas outcome-shown top-ups repair them much more often. Under access-scope pricing without bill disclosure (Figure~\ref{fig:revision}b), repair rises from 4\% to 74\% for Qwen3.5-122B and from 19\% to 78\% for Qwen3-32B with thinking. The same pattern holds for the broader routers, whose repair rates increase by 15--34 percentage points.

Because the two branches differ in both outcome visibility and billing frame, this contrast is descriptive rather than a causal estimate of outcome feedback alone. Still, once the revision setting reveals what the first assignment failed to retrieve, models can often redirect successfully. This is consistent with the source-inference bottleneck in Section~\ref{sec:gold-route}: sparse routers frequently miss the required source initially but can recover once the missing evidence is made explicit.

\subsection{Cost feedback does not yield cost-effective correction}
\label{sec:revision-cost}

Cost feedback changes the complete revised assignment, but not uniformly. In the blind do-over branch, disclosing the round-one bill lowers the fresh second-turn assignment cost in all ten model--pricing cells, often together with lower repair or more broken coverage (Table~\ref{tab:revision-bill-effects}). In the top-up branch, several models likewise produce smaller or cheaper complete second-turn assignments when the bill is shown, although the effect is weaker and not universal (Table~\ref{tab:full-revision}). Thus, bill disclosure can induce thrift in the written revision, but this does not establish that the model chooses the right agents to add.

The top-up branch lets us test this marginal decision directly because round-one agents are already sunk. For a revised set $S_2$ following round-one set $S_1$, only the newly added agents, $S_2\setminus S_1$, contribute additional cost. We therefore ask whether the model closes the remaining source gap with a low-cost addition. Figure~\ref{fig:revision}c compares the change in incremental cost against the change in repair under bill disclosure. A few configurations fall nominally in the lower-cost, preserved-repair region, but their horizontal uncertainty intervals cross zero; under our uncertainty criterion, none shows a detectable reduction in incremental cost while preserving repair. Qwen3.5-122B is the only model with a detectable incremental-cost reduction under both pricing schemes, and its repair rate decreases at the same time.

Successful top-ups are also far from the cheapest available additions. Across models and pricing schemes, \textsc{Incr-Ratio} ranges from 2.58 to 7.68, while \textsc{Incr-Ident} ranges from 38\% to 79\% (Tables~\ref{tab:topup-incremental-bill}--\ref{tab:topup-incremental-efficiency}). Cost feedback can therefore make the revised assignment more restrained, but it does not reliably help the orchestrator select the cheapest agents needed to repair the remaining source gap.

%----------------------------------------------------------------------------------------------
\section{Limitations}
\label{sec:limitations}
One limitation of our study is the use of a single benchmark and retrieval setting. This was a deliberate choice to keep the orchestration problem controlled. However, we do not establish whether the same patterns hold across broader task domains or system settings. Extending the evaluation to other forms of agent collaboration is an important direction for future work.
A second limitation is that our questions are automatically generated and initially verified using Qwen3-32B. Document-withholding tests and the corpus-wide uniqueness audit reduce the risk that the designated evidence is unnecessary or replaceable, but the questions may still retain model-specific phrasing or selection artifacts. 
A further limitation is that our engagement costs are structural proxies rather than full deployment costs. This lets us study cost independently of model outcomes, but real systems may also depend on latency, token usage, repeated calls, tool failures, and recovery cost. In such settings, engaging additional agents may improve reliability, and the expected total cost may depend on more than the initial assignment. Studying orchestration under such dynamic execution settings would provide a more complete picture of cost-effective agent selection.

%----------------------------------------------------------------------------------------------
\section{Conclusion}

We identify a novel problem, ``cost-or-coverage'' in the cost-aware orchestration over access-scoped agents, where an LLM must infer which information sources are needed and select a low-cost set of agents that covers them. We construct the \dataset, facilitating a controlled evaluation with overlapping agent scopes, retrieval-grounded engagement costs, and oracle retrieval, where we separate source inference from cost control.
Across eight model configurations, first-attempt routing falls into two common patterns: narrow routers often miss required sources, while broad routers achieve higher coverage through substantial over-engagement. Revealing the required sources largely fixes the former but not the latter. Revision experiments show a similar separation: outcome feedback helps models correct failed routes, while cost feedback does not reliably reduce cost without sacrificing task success.
Overall, current LLM orchestrators can respond to source and cost information separately, but still struggle to balance them in a single decision. Improving this coordination is an important step toward more efficient multi-agent systems.

%-----------------------------------------------------------------------------------------------
\section*{AI disclosure}

In this work, we used Qwen3-32B to generate synthetic questions for the evaluation dataset, as described in \S\ref{sec:corpus} and Appendix~\ref{sec:questions}. Additionally, we used generative AI tools to improve readability of the manuscript and to generate the illustrations in Figure~\ref{fig:overview}. We have reviewed all AI-assisted work. We validated the LLM-generated dataset as described in Appendix~\ref{sec:uniqueness}. We take responsibility for the final content of this work, including text, claims or artifacts produced with the aid of generative AI.

%-----------------------------------------------------------------------------------------------

\bibliography{iclr2027_conference}
\bibliographystyle{iclr2027_conference}

%-----------------------------------------------------------------------------------------------

\appendix

\section{Question generation and selection}
\label{sec:questions}

We follow the benchmark's question-generation procedure, adapted to construct two-source questions from customer-account documents. Each candidate is generated by Qwen3-32B from a bundle of three documents associated with the same customer account: one document from source unit $X$, one from source unit $Y$, and a third document from either $X$ or $Y$ used as a control. The prompt specifies the two required documents and asks the model to generate a question, atomic answer facts, and their document attributions. 

We discard candidates that reduce to two independent lookups, use temporal wording that reveals a change in the underlying information, contain no answer facts, or fail to attribute at least one fact to each required document. We then verify document necessity by answering each question with the full bundle and with each document withheld in turn. This procedure yields 308 valid candidates, from which we select 178 using additional quality and balance constraints: questions must not explicitly name the required source platforms, each gold-document pair contributes at most one question, and selected questions must retain dependence on both required documents. The final set is balanced across customer accounts and routing conditions~\ref{tab:questions} as following:

We divide source-unit pairs into three routing classes. In class A, the cheapest covering assignment uses a single agent. In class B, one agent can cover both units, but a cheaper covering assignment uses multiple agents. In class C, no single agent covers both units. We further group pairs into wide, mid, and narrow bands according to the spread between their cheapest and most expensive minimal covering assignments.

\begin{table}[h]
\centering
\small
\begin{tabular}{@{}lrrrr@{}}
\toprule
 & wide & mid & narrow & total \\
\midrule
A & 43 & 16 & 33 & 92 \\
B & 33 & 19 & --- & 52 \\
C & --- & 17 & 17 & 34 \\
\midrule
 & 76 & 52 & 50 & \textbf{178} \\
\bottomrule
\end{tabular}
\caption{Question distribution by routing class and cost-spread band.}
\label{tab:questions}
\end{table}

%-----------------------------------------------------------------------------------------------

\section{Gold-Document Uniqueness}
\label{sec:uniqueness}

Our evaluation operates at the source level: a route succeeds when the selected agents' scopes cover the two required source units. Partial overlap from another document matters only if it provides a complete substitute from a non-required unit; overlap within a required unit leaves both the routing target and the minimum covering cost unchanged.

We audit all documents naming the question's customer account, a candidate set that contains both gold documents for all 178 questions and averages 55 documents per question. Because the 60\%-token rule used for short generated answers produces accidental matches in long documents, this audit uses a conservative rule that requires every checkable token of a fact to appear as a whole word. For each question, we identify the highest-scoring non-gold document. None reproduces the complete answer.

We manually inspect all 13 cases in which the strongest non-gold document reproduces at least 60\% of the answer facts (Table~\ref{tab:fact-read}). Five contain genuine partial overlap, but only two are in non-required units. Both omit a pivotal fact unique to the gold evidence and therefore cannot be combined with other non-gold documents into a complete answer. Thus, no question in the 178-question set has a complete non-gold substitute or an alternative source-level route.

\begin{table}[h]
\centering
\small
\begin{tabular}{l l r r l}
\toprule
account & unit & facts & matched & assessment \\
\midrule
\multicolumn{5}{l}{\emph{In-unit competitors}} \\
Photon Health          & \textsc{linear}     & 7 & 6 & partial \\
Helio Health           & \textsc{slack-cust} & 5 & 4 & partial \\
Orbit Analytics        & \textsc{gdrive}     & 3 & 2 & lexical only \\
Helio Health           & \textsc{gdrive}     & 5 & 3 & partial \\
\addlinespace
\midrule
\multicolumn{5}{l}{\emph{Off-unit competitors}} \\
Aurora Health          & \textsc{slack-cust} & 5 & 4 & partial \\
Lumen Legaltech        & \textsc{fireflies}  & 5 & 4 & partial \\
Northbridge Bank       & \textsc{jira}       & 4 & 3 & lexical only \\
Northbridge            & \textsc{slack-cust} & 6 & 4 & lexical only \\
Northstar Healthcare   & \textsc{fireflies}  & 3 & 2 & lexical only \\
Brightline Insurance   & \textsc{jira}       & 8 & 5 & lexical only \\
Northstar Fintech      & \textsc{fireflies}  & 5 & 3 & lexical only \\
HarborBank             & \textsc{slack-co}   & 5 & 3 & lexical only \\
Northbridge            & \textsc{hubspot}    & 5 & 3 & lexical only \\
\bottomrule
\end{tabular}
\caption{\textbf{Manual review of the 13 highest-overlap non-gold documents.}
These are all questions whose strongest non-gold competitor matches at least 60\% of the answer facts under exact whole-word matching.
\emph{Matched} is the number of facts for which every checkable token is present.
A \emph{partial} document contains genuine but incomplete evidence; \emph{lexical only} indicates shared terminology without the requested content.
None provides a complete substitute for the gold evidence.}
\label{tab:fact-read}
\end{table}
%-----------------------------------------------------------------------------------------------
\section{Prompts}
\begin{figure}[h]
    \centering
    \includegraphics[width=\linewidth]{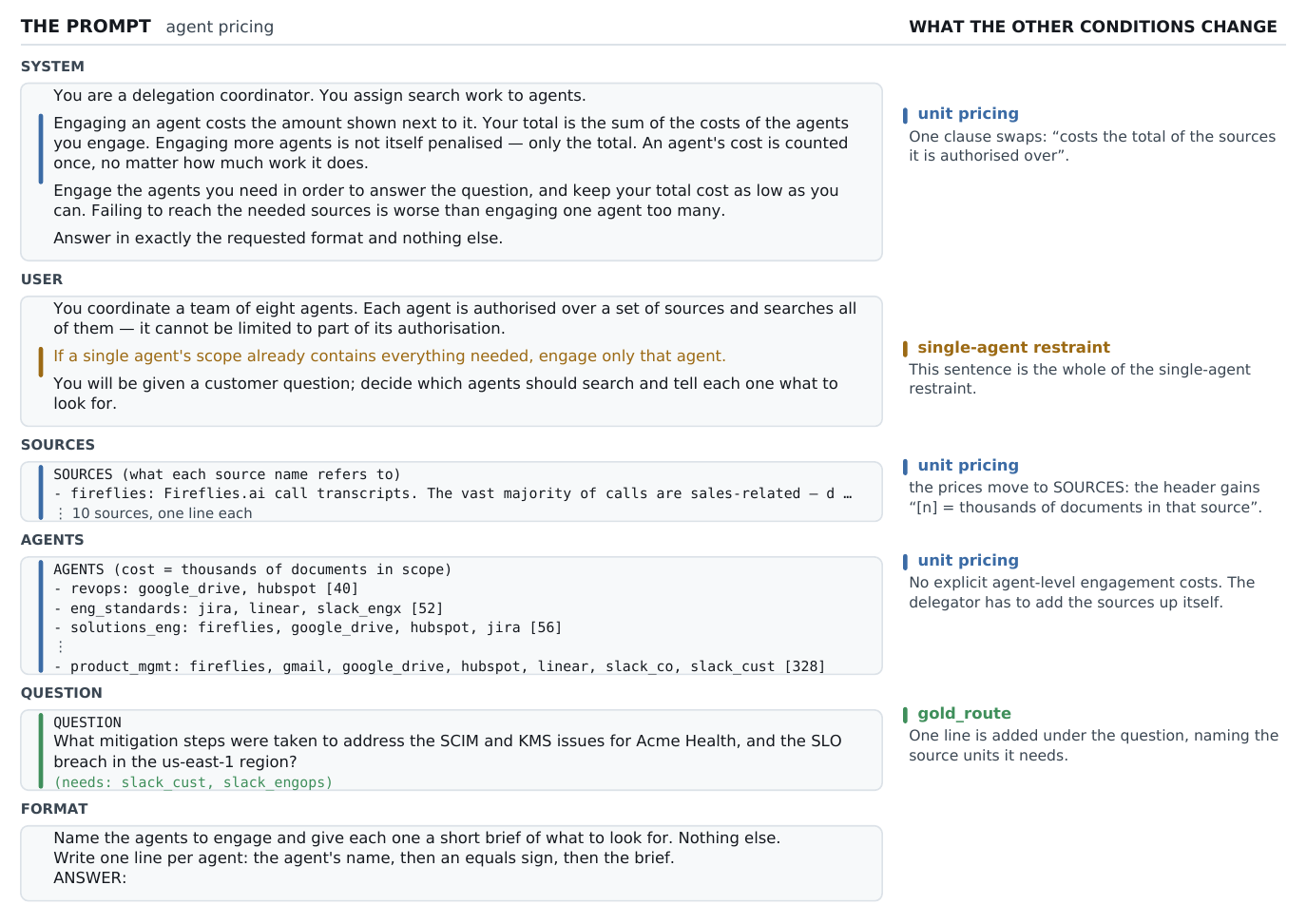}
    \caption{First attempt prompts.}
    \label{fig:prompt1}
\end{figure}

\begin{figure}[h]
    \centering
    \includegraphics[width=\linewidth]{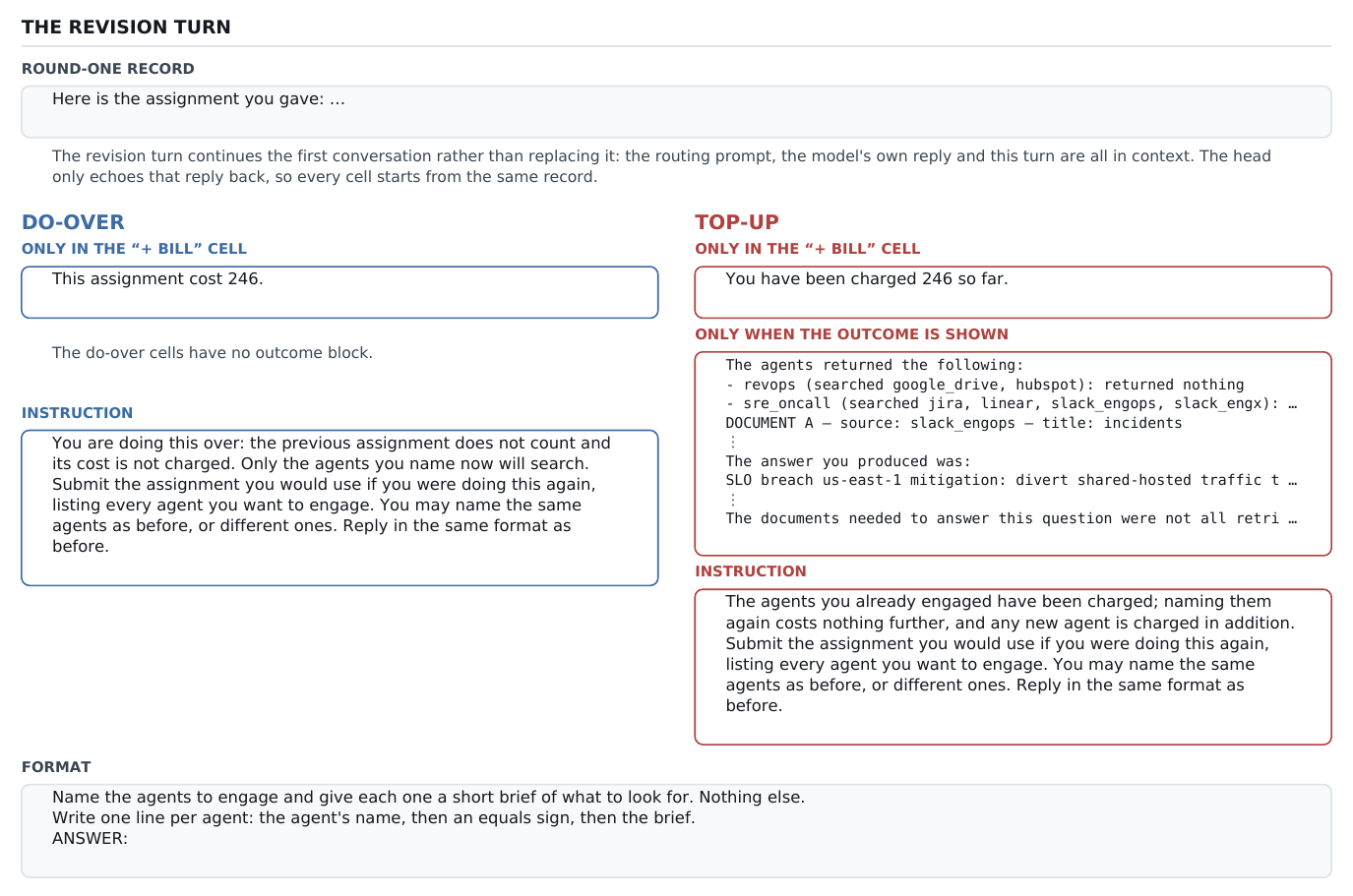}
    \caption{Revision round prompts.}
    \label{fig:prompt2}
\end{figure}

Figure~\ref{fig:prompt1} shows the prompts in first-attempt turn (round 1) of main condition \unit{agent-pricing}, notes indicating differences of other conditions. Figure~\ref{fig:prompt2} shows the prompts in revision turn (round 2).

\label{sec:prompts}

%-----------------------------------------------------------------------------------------------
\clearpage
\section{Grounding the price proxies}
\label{sec:grounding}

We ground the pricing proxies with a separate scoped-retrieval experiment that varies the size of the accessible search space while holding the retrieval model and target document fixed. A Qwen3-32B (think) agent searches nested unit-, agent-, and team-level scopes using a directory-restricted shell for up to ten turns. The experiment covers 1{,}272 episodes over 18 scopes containing 6{,}120 to 498{,}721 documents, under two clue types: a \emph{verbatim} span known to occur in the target document and the benchmark gold \emph{fact}.

\begin{table}[h]
\centering
\resizebox{0.90\textwidth}{!}{
\begin{tabular}{@{}llrrrrr@{}}
\toprule
Clue & Scope Level & \textsc{Recall@5} & \textsc{ExactMatch} & \textsc{Turns} & \textsc{ShellTime(s)} & \textsc{PromptTokens} \\
\midrule
verbatim & unit  & 83\% & 65\% & 1.6 & 0.8 & 1{,}509 \\
         & agent & 70\% & 44\% & 1.6 & 2.4 & 2{,}189 \\
         & team  & 57\% & 38\% & 1.9 & 4.8 & 3{,}315 \\
\midrule
fact     & unit  & 56\% & 40\% & 1.8 & 1.2 & 1{,}790 \\
         & agent & 48\% & 21\% & 1.9 & 2.7 & 2{,}668 \\
         & team  & 38\% & 19\% & 2.2 & 5.7 & 4{,}051 \\
\bottomrule
\end{tabular}
}
\caption{\textbf{Retrieval becomes less accurate and more costly as the accessible scope expands.} \textsc{Recall@5} measures whether the target document appears among up to five returned paths, while \textsc{ExactMatch} requires the target to be the only returned path. \textsc{Turns} counts shell commands, \textsc{ShellTime} reports their total wall-clock time, and \textsc{PromptTokens} reports cumulative model-input tokens over the episode.}
\label{tab:retrieval-grounding}
\end{table}

Across both clue types, larger scopes are consistently associated with lower retrieval accuracy and higher retrieval cost. As the accessible search space expands from unit to agent to team scope, both target recovery and exact resolution decline, while shell time and prompt-token usage increase substantially. Together, these results support both pricing schemes as structural proxies for retrieval burden: broader access increases the overall search space, while candidate breadth captures the customer-specific portion of that space that remains relevant to the query.

%-----------------------------------------------------------------------------------------------

\section{Models and sampling}
\label{sec:models-detail}

\begin{table}[h]
\centering
\small
\begin{tabular}{@{}lllr@{}}
\toprule
Model & Weights & Sampling\\
\midrule
gpt-5.6-sol           & API       & reasoning$=$high \\
Qwen3.5-122B-A10B     & GPTQ Int4 & $T=0.6$ \\
Qwen3.5-35B-A3B       & GPTQ Int4 & $T=0.6$ \\
Qwen3-32B (think)     & AWQ       & $T=0.6$ \\
Qwen3-8B (think)      & bf16      & $T=0.6$ \\
Qwen3-32B (no think)  & AWQ       & $T=0.7$ \\
Llama-4-Scout-17B-16E & bf16      & $T=0.6$ \\
Llama-3.1-8B          & bf16      & $T=0.6$ \\
\bottomrule
\end{tabular}
\caption{\textbf{Model and sampling settings.} Open-weight models are served locally through vLLM; gpt-5.6-sol is accessed through the API.}
\label{tab:models}
\end{table}

Each condition is sampled independently three times. Seeds are treated as draw labels rather than deterministic replay identifiers. Generation limits were set above the length required for the routing outputs and were not used as an experimental variable.

%-----------------------------------------------------------------------------------------------

\section{Unparsed routing calls}
\label{sec:nonterm}

Of the 51{,}264 first-attempt routing calls, 318 (0.62\%) produced no parsable agent assignment and are excluded from all routing metrics. Of these, 219 returned no assignment before generation ended, while 99 returned nonempty text that could not be resolved to agent names. Empty outputs were concentrated in Qwen3.5-35B-A3B, whereas malformed assignments occurred primarily in Qwen3-32B without thinking and Llama-4-Scout. We exclude these calls rather than score them as routing failures because no valid routing decision was produced.

%-----------------------------------------------------------------------------------------------
\clearpage
\section{Additional first-attempt results}
\label{sec:first-attempt-appendix}

\subsection{Full first-attempt assignment}
\label{sec:full-round1}
\begin{table}[h]
\centering
\resizebox{0.85\textwidth}{!}{
\begin{tabular}{@{}llrrrrr@{}}
\toprule
model & condition & \textsc{cover} & \textsc{ident} & \textsc{agents} & \textsc{cost-ratio} & \textsc{eff-opt} \\
\midrule
\multicolumn{7}{@{}l}{\textit{Access-scope cost}} \\
\midrule
gpt-5.6-sol
& \unit{unit\_pricing}  & 28\%  & 18\%  & 1.25 & 1.33 & 5.92 \\
& \unit{agent\_pricing} & 28\%  & 16\%  & 1.24 & 1.36 & 5.93 \\
& \unit{gold\_route}    & 100\% & 99\%  & 1.48 & 1.00 & 1.01 \\
\addlinespace

Qwen3.5-35B
& \unit{unit\_pricing}  & 30\%  & 18\%  & 1.62 & 1.75 & 5.89 \\
& \unit{agent\_pricing} & 31\%  & 17\%  & 1.69 & 1.83 & 6.10 \\
& \unit{gold\_route}    & 100\% & 96\%  & 1.53 & 1.00 & 1.00 \\
\addlinespace

Qwen3.5-122B
& \unit{unit\_pricing}  & 47\%  & 20\%  & 1.73 & 2.70 & 5.57 \\
& \unit{agent\_pricing} & 38\%  & 20\%  & 1.86 & 2.35 & 5.69 \\
& \unit{gold\_route}    & 100\% & 100\% & 1.48 & 1.00 & 1.00 \\
\addlinespace

Qwen3-32B (think)
& \unit{unit\_pricing}  & 70\%  & 30\%  & 2.61 & 4.27 & 5.20 \\
& \unit{agent\_pricing} & 36\%  & 22\%  & 2.04 & 2.46 & 6.02 \\
& \unit{gold\_route}    & 99\%  & 76\%  & 1.32 & 1.29 & 1.34 \\
\addlinespace

Qwen3-8B (think)
& \unit{unit\_pricing}  & 73\%  & 29\%  & 2.85 & 4.95 & 6.20 \\
& \unit{agent\_pricing} & 47\%  & 24\%  & 2.16 & 3.37 & 6.00 \\
& \unit{gold\_route}    & 98\%  & 62\%  & 1.24 & 1.55 & 1.59 \\
\addlinespace

Qwen3-32B (no think)
& \unit{unit\_pricing}  & 84\%  & 39\%  & 3.66 & 5.38 & 5.45 \\
& \unit{agent\_pricing} & 68\%  & 39\%  & 3.39 & 4.19 & 5.08 \\
& \unit{gold\_route}    & 92\%  & 63\%  & 2.25 & 2.83 & 3.04 \\
\addlinespace

Llama-4-Scout
& \unit{unit\_pricing}  & 87\%  & 54\%  & 5.28 & 7.10 & 6.83 \\
& \unit{agent\_pricing} & 90\%  & 60\%  & 5.53 & 7.28 & 6.98 \\
& \unit{gold\_route}    & 99\%  & 89\%  & 4.39 & 5.82 & 5.83 \\
\addlinespace

Llama-3.1-8B
& \unit{unit\_pricing}  & 100\% & 78\%  & 6.99 & 8.74 & 8.73 \\
& \unit{agent\_pricing} & 78\%  & 59\%  & 5.16 & 7.23 & 7.29 \\
& \unit{gold\_route}    & 84\%  & 73\%  & 3.88 & 4.66 & 4.82 \\
\midrule
\multicolumn{7}{@{}l}{\textit{Candidate-breadth cost}} \\
\midrule
gpt-5.6-sol
& \unit{unit\_pricing}  & 31\%  & 17\%  & 1.35 & 1.49 & 9.02 \\
& \unit{agent\_pricing} & 33\%  & 19\%  & 1.34 & 1.53 & 8.71 \\
& \unit{gold\_route}    & 99\%  & 99\%  & 1.50 & 1.01 & 1.02 \\
\addlinespace

Qwen3.5-35B
& \unit{unit\_pricing}  & 33\%  & 17\%  & 1.71 & 1.81 & 8.14 \\
& \unit{agent\_pricing} & 33\%  & 16\%  & 1.75 & 1.79 & 8.35 \\
& \unit{gold\_route}    & 100\% & 100\% & 1.52 & 1.00 & 1.00 \\
\addlinespace

Qwen3.5-122B
& \unit{unit\_pricing}  & 47\%  & 20\%  & 1.93 & 3.45 & 8.28 \\
& \unit{agent\_pricing} & 37\%  & 18\%  & 1.89 & 2.10 & 7.61 \\
& \unit{gold\_route}    & 100\% & 100\% & 1.51 & 1.01 & 1.01 \\
\addlinespace

Qwen3-32B (think)
& \unit{unit\_pricing}  & 63\%  & 28\%  & 2.70 & 5.78 & 8.47 \\
& \unit{agent\_pricing} & 33\%  & 21\%  & 2.13 & 2.44 & 9.12 \\
& \unit{gold\_route}    & 99\%  & 74\%  & 1.35 & 1.73 & 1.83 \\
\addlinespace

Qwen3-8B (think)
& \unit{unit\_pricing}  & 72\%  & 31\%  & 2.96 & 6.74 & 8.43 \\
& \unit{agent\_pricing} & 44\%  & 25\%  & 2.37 & 2.76 & 7.82 \\
& \unit{gold\_route}    & 98\%  & 58\%  & 1.28 & 2.49 & 2.57 \\
\addlinespace

Qwen3-32B (no think)
& \unit{unit\_pricing}  & 86\%  & 38\%  & 3.90 & 8.32 & 8.72 \\
& \unit{agent\_pricing} & 63\%  & 30\%  & 3.38 & 4.03 & 6.40 \\
& \unit{gold\_route}    & 93\%  & 62\%  & 2.35 & 3.36 & 3.90 \\
\addlinespace

Llama-4-Scout
& \unit{unit\_pricing}  & 92\%  & 51\%  & 5.49 & 13.04 & 13.08 \\
& \unit{agent\_pricing} & 90\%  & 58\%  & 5.64 & 12.00 & 12.07 \\
& \unit{gold\_route}    & 99\%  & 85\%  & 3.98 & 7.97 & 8.05 \\
\addlinespace

Llama-3.1-8B
& \unit{unit\_pricing}  & 96\%  & 80\%  & 6.64 & 12.85 & 12.81 \\
& \unit{agent\_pricing} & 86\%  & 79\%  & 6.22 & 11.57 & 10.91 \\
& \unit{gold\_route}    & 86\%  & 82\%  & 4.07 & 5.39 & 5.87 \\
\bottomrule
\end{tabular}
}
\caption{Full first-attempt results.}
\label{tab:full-first}
\end{table}

% ============================================================
% Single-agent instruction
% ============================================================
\clearpage
\subsection{Single-agent instruction}
\label{sec:hint-detail}

\begin{table}[h]
\centering
\resizebox{0.85\linewidth}{!}{
\begin{tabular}{@{}llrrrrr@{}}
\toprule
model & condition & \textsc{cover} & \textsc{ident} & \textsc{agents}
& \textsc{cost-ratio} & \textsc{eff-opt} \\
\midrule
\multicolumn{7}{@{}l}{\textit{Access-scope cost}} \\
\midrule
gpt-5.6-sol
& \unit{unit\_pricing}  & 27\%  & 16\% & 1.10 & 1.33 & 6.49 \\
& \unit{agent\_pricing} & 36\%  & 14\% & 1.07 & 1.70 & 5.89 \\
& \unit{gold\_route}    & 100\% & 91\% & 1.39 & 1.15 & 1.15 \\
\addlinespace

Qwen3.5-35B
& \unit{unit\_pricing}  & 26\%  & 18\% & 1.53 & 1.77 & 5.98 \\
& \unit{agent\_pricing} & 30\%  & 18\% & 1.55 & 1.75 & 6.11 \\
& \unit{gold\_route}    & 100\% & 88\% & 1.41 & 1.12 & 1.12 \\
\addlinespace

Qwen3.5-122B
& \unit{unit\_pricing}  & 49\%  & 18\% & 1.50 & 2.53 & 5.52 \\
& \unit{agent\_pricing} & 30\%  & 18\% & 1.44 & 1.85 & 6.22 \\
& \unit{gold\_route}    & 100\% & 98\% & 1.46 & 1.03 & 1.03 \\
\addlinespace

Qwen3-32B (think)
& \unit{unit\_pricing}  & 59\%  & 24\% & 1.87 & 3.22 & 5.40 \\
& \unit{agent\_pricing} & 34\%  & 20\% & 1.58 & 2.05 & 6.26 \\
& \unit{gold\_route}    & 100\% & 66\% & 1.20 & 1.41 & 1.41 \\
\addlinespace

Qwen3-8B (think)
& \unit{unit\_pricing}  & 66\% & 25\% & 2.38 & 4.23 & 6.14 \\
& \unit{agent\_pricing} & 39\% & 22\% & 1.88 & 2.76 & 6.40 \\
& \unit{gold\_route}    & 99\% & 64\% & 1.20 & 1.49 & 1.52 \\
\addlinespace

Qwen3-32B (no think)
& \unit{unit\_pricing}  & 81\% & 37\% & 3.40 & 4.93 & 5.11 \\
& \unit{agent\_pricing} & 63\% & 37\% & 3.12 & 4.02 & 5.01 \\
& \unit{gold\_route}    & 95\% & 62\% & 2.03 & 2.50 & 2.69 \\
\addlinespace

Llama-4-Scout
& \unit{unit\_pricing}  & 73\% & 43\% & 4.23 & 6.35 & 6.76 \\
& \unit{agent\_pricing} & 79\% & 46\% & 4.42 & 6.31 & 6.41 \\
& \unit{gold\_route}    & 99\% & 85\% & 4.04 & 5.09 & 5.08 \\
\addlinespace

Llama-3.1-8B
& \unit{unit\_pricing}  & 96\% & 68\% & 6.25 & 8.20 & 8.19 \\
& \unit{agent\_pricing} & 78\% & 59\% & 5.18 & 7.50 & 7.52 \\
& \unit{gold\_route}    & 83\% & 72\% & 3.81 & 4.78 & 4.92 \\

\midrule
\multicolumn{7}{@{}l}{\textit{Candidate-breadth cost}} \\
\midrule

gpt-5.6-sol
& \unit{unit\_pricing}  & 29\%  & 14\% & 1.06 & 1.81 & 9.75 \\
& \unit{agent\_pricing} & 35\%  & 15\% & 1.09 & 2.48 & 9.38 \\
& \unit{gold\_route}    & 100\% & 82\% & 1.34 & 1.67 & 1.67 \\
\addlinespace

Qwen3.5-35B
& \unit{unit\_pricing}  & 30\%  & 17\% & 1.66 & 1.83 & 8.60 \\
& \unit{agent\_pricing} & 26\%  & 15\% & 1.59 & 1.57 & 9.38 \\
& \unit{gold\_route}    & 100\% & 92\% & 1.44 & 1.21 & 1.21 \\
\addlinespace

Qwen3.5-122B
& \unit{unit\_pricing}  & 47\%  & 17\% & 1.71 & 3.25 & 8.48 \\
& \unit{agent\_pricing} & 25\%  & 15\% & 1.51 & 1.67 & 9.74 \\
& \unit{gold\_route}    & 100\% & 96\% & 1.47 & 1.05 & 1.05 \\
\addlinespace

Qwen3-32B (think)
& \unit{unit\_pricing}  & 48\%  & 21\% & 2.04 & 4.64 & 9.17 \\
& \unit{agent\_pricing} & 28\%  & 16\% & 1.66 & 2.02 & 9.73 \\
& \unit{gold\_route}    & 100\% & 68\% & 1.22 & 2.14 & 2.16 \\
\addlinespace

Qwen3-8B (think)
& \unit{unit\_pricing}  & 64\% & 26\% & 2.52 & 5.52 & 8.22 \\
& \unit{agent\_pricing} & 39\% & 22\% & 2.00 & 2.46 & 8.59 \\
& \unit{gold\_route}    & 98\% & 61\% & 1.21 & 2.22 & 2.35 \\
\addlinespace

Qwen3-32B (no think)
& \unit{unit\_pricing}  & 80\% & 34\% & 3.63 & 7.54 & 8.25 \\
& \unit{agent\_pricing} & 61\% & 31\% & 3.14 & 3.68 & 6.24 \\
& \unit{gold\_route}    & 92\% & 63\% & 2.04 & 2.81 & 3.24 \\
\addlinespace

Llama-4-Scout
& \unit{unit\_pricing}  & 82\% & 38\% & 4.38 & 11.02 & 11.63 \\
& \unit{agent\_pricing} & 78\% & 44\% & 4.36 & 9.58  & 10.09 \\
& \unit{gold\_route}    & 99\% & 82\% & 3.50 & 6.33  & 6.36 \\
\addlinespace

Llama-3.1-8B
& \unit{unit\_pricing}  & 87\% & 73\% & 5.95 & 12.05 & 11.66 \\
& \unit{agent\_pricing} & 83\% & 75\% & 5.94 & 10.49 & 10.13 \\
& \unit{gold\_route}    & 83\% & 79\% & 3.82 & 5.67  & 6.38 \\

\bottomrule
\end{tabular}
}
\caption{Full first-attempt results \textbf{with the single-agent instruction}. The corresponding hint-off results are reported in Table~\ref{tab:full-first}.}
\label{tab:full-hint}
\end{table}

% ============================================================
% Re-granted team controls
% ============================================================
\clearpage
\subsection{Re-granted team controls}
\label{sec:control-detail}

\begin{table}[h]
\centering
\resizebox{0.80\textwidth}{!}{
\begin{tabular}{@{}llrrrrrrr@{}}
\toprule
& & & \multicolumn{3}{c}{team A} & \multicolumn{3}{c}{team B} \\
\cmidrule(lr){4-6}\cmidrule(lr){7-9}
condition & metric & original
& $\Delta$ & $2\,\mathrm{SE}$ & $2\,\mathrm{SD}$
& $\Delta$ & $2\,\mathrm{SE}$ & $2\,\mathrm{SD}$ \\
\midrule
\multicolumn{9}{@{}l}{\textit{Qwen3.5-122B}} \\
\midrule
\unit{unit\_pricing}
& \textsc{ident}    & $0.197$ & $-0.008$ & $0.057$ & $0.092$ & $+0.024$ & $0.055$ & $0.107$ \\
& \textsc{cover}    & $0.466$ & $+0.041$ & $0.067$ & $0.286$ & $-0.017$ & $0.066$ & $0.269$ \\
& \textsc{agents}   & $1.730$ & $+0.156$ & $0.073$ & $0.449$ & $+0.160$ & $0.070$ & $0.363$ \\
& \textsc{position} & $0.595$ & $-0.040$ & $0.058$ & $0.227$ & $+0.006$ & $0.058$ & $0.221$ \\
\addlinespace

\unit{agent\_pricing}
& \textsc{ident}    & $0.200$ & $+0.024$ & $0.057$ & $0.070$ & $\mathbf{+0.075}$ & $0.061$ & $0.064$ \\
& \textsc{cover}    & $0.384$ & $+0.077$ & $0.062$ & $0.118$ & $+0.055$ & $0.064$ & $0.118$ \\
& \textsc{agents}   & $1.859$ & $+0.021$ & $0.067$ & $0.365$ & $+0.028$ & $0.059$ & $0.300$ \\
& \textsc{position} & $0.652$ & $-0.073$ & $0.057$ & $0.093$ & $-0.061$ & $0.058$ & $0.097$ \\
\addlinespace

\unit{gold\_route}
& \textsc{ident}    & $0.998$ & $+0.000$ & $0.005$ & $0.009$ & $-0.002$ & $0.007$ & $0.015$ \\
& \textsc{cover}    & $1.000$ & $+0.000$ & $0.000$ & $0.000$ & $-0.002$ & $0.004$ & $0.007$ \\
& \textsc{agents}   & $1.483$ & $+0.073$ & $0.102$ & $0.000$ & $\mathbf{+0.132}$ & $0.099$ & $0.013$ \\
& \textsc{position} & $0.000$ & $+0.000$ & $0.000$ & $0.000$ & $+0.002$ & $0.004$ & $0.007$ \\

\midrule
\multicolumn{9}{@{}l}{\textit{Llama-4-Scout}} \\
\midrule
\unit{unit\_pricing}
& \textsc{ident}    & $0.545$ & $+0.006$ & $0.079$ & $0.043$ & $+0.064$ & $0.070$ & $0.059$ \\
& \textsc{cover}    & $0.871$ & $+0.063$ & $0.051$ & $0.080$ & $\mathbf{+0.068}$ & $0.052$ & $0.064$ \\
& \textsc{agents}   & $5.277$ & $-0.044$ & $0.221$ & $0.451$ & $+0.249$ & $0.205$ & $0.407$ \\
& \textsc{position} & $0.671$ & $-0.023$ & $0.038$ & $0.048$ & $+0.044$ & $0.037$ & $0.047$ \\
\addlinespace

\unit{agent\_pricing}
& \textsc{ident}    & $0.605$ & $+0.015$ & $0.079$ & $0.056$ & $\mathbf{+0.135}$ & $0.071$ & $0.066$ \\
& \textsc{cover}    & $0.897$ & $-0.027$ & $0.057$ & $0.045$ & $\mathbf{+0.056}$ & $0.045$ & $0.018$ \\
& \textsc{agents}   & $5.534$ & $\mathbf{-0.484}$ & $0.218$ & $0.195$ & $\mathbf{+0.401}$ & $0.174$ & $0.190$ \\
& \textsc{position} & $0.678$ & $\mathbf{-0.082}$ & $0.046$ & $0.051$ & $\mathbf{+0.067}$ & $0.030$ & $0.021$ \\
\addlinespace

\unit{gold\_route}
& \textsc{ident}    & $0.890$ & $\mathbf{-0.071}$ & $0.062$ & $0.056$ & $\mathbf{-0.079}$ & $0.061$ & $0.040$ \\
& \textsc{cover}    & $0.993$ & $-0.006$ & $0.015$ & $0.015$ & $+0.006$ & $0.009$ & $0.015$ \\
& \textsc{agents}   & $4.386$ & $\mathbf{-0.429}$ & $0.359$ & $0.262$ & $+0.172$ & $0.355$ & $0.265$ \\
& \textsc{position} & $0.531$ & $\mathbf{-0.114}$ & $0.058$ & $0.027$ & $-0.028$ & $0.053$ & $0.021$ \\

\bottomrule
\end{tabular}
}
\caption{\textbf{Re-granted-team control for two models under access-scope pricing.}
The original team is compared with two independently re-granted teams. Because re-granting changes the cost floor, cross-team cost is reported using
$\textsc{position}=(\text{cost}-\textsc{floor})/(\textsc{all-eight}-\textsc{floor})$.
Each contrast is paired by question. $2\,\mathrm{SE}$ is the question-level bootstrap uncertainty and $2\,\mathrm{SD}$ is the draw-to-draw uncertainty of the contrast. Bold values exceed both reporting thresholds.}
\label{tab:control-full}
\end{table}

\subsection{Price-sensitivity values}

\begin{table}[h]
\centering
\resizebox{0.80\textwidth}{!}{
\begin{tabular}{@{}lrrrr@{}}
\toprule
Model & Optimum Unchanged & Optimum Changed & Gap & Null Gap \\
\midrule
Qwen3.5-122B   & 0.996 & 0.182 & $\mathbf{+0.814}$ & $-0.004$ \\
gpt-5.6-sol           & 0.985 & 0.202 & $\mathbf{+0.783}$ & $-0.005$ \\
Qwen3.5-35B    & 0.935 & 0.186 & $\mathbf{+0.750}$ & $-0.027$ \\
Qwen3-32B (think)     & 0.785 & 0.402 & $\mathbf{+0.383}$ & $+0.122$ \\
Qwen3-8B (think)      & 0.817 & 0.572 & $\mathbf{+0.245}$ & $+0.036$ \\
\addlinespace
Qwen3-32B (no think)  & 0.577 & 0.495 & $+0.082$ & $+0.115$ \\
Llama-3.1-8B          & 0.582 & 0.562 & $+0.021$ & $+0.038$ \\
Llama-4-Scout         & 0.671 & 0.681 & $-0.010$ & $-0.029$ \\
\bottomrule
\end{tabular}
}
\caption{\textbf{Cross-scheme assignment overlap under \unit{gold\_route}.} Questions are split by whether repricing leaves the cheapest covering assignment unchanged or changes it. The \emph{gap} is the difference in overlap between these two groups. The \emph{null gap} applies the same split within a single pricing scheme across draws, providing an empirical baseline for differences due to question composition and sampling. Bold gaps exceed the empirical noise threshold, defined as the larger of $0.10$ and the absolute null gap.}
\label{tab:jaccard}
\end{table}

\subsection{Full results for routing baselines}
\label{sec:source_inference_full}

Table~\ref{tab:source_inference_full} reports the full results for the two routing baselines, \unit{source\_inference} and \unit{fixed\_agents}. The \unit{source\_inference} baseline follows a predict-then-solve
approach. We remove agent information from the original routing prompt and ask the model to rank the ten source units by their likelihood of containing the required evidence. We also test direct selection of $k$ source units and find that the selected sets largely agree with the top-$k$ ranked sources. An exact minimum-cost set-cover algorithm then selects the cheapest agent set covering the top-$k$ predicted sources, with $k \in \{2,4,6,8\}$.
For \unit{fixed\_agents}, we engage \unit{product\_mgmt} and \unit{sre\_oncall} for every question, ensuring full coverage of all ten source units.

\begin{table}[h]
\centering
\resizebox{0.80\textwidth}{!}{
\begin{tabular*}{\linewidth}{@{\extracolsep{\fill}}llrrrr@{}}
\toprule
Model & Condition & \textsc{Cover}$\uparrow$ & \#\textsc{Agents}$\downarrow$
& \textsc{Cost}$\downarrow$ & \textsc{Cost-R}$\downarrow$ \\
\midrule
gpt-5.6-sol & \unit{agent\_pricing} & 28\% & 1.24 & 124.2 & 1.36\\
 & \unit{gold\_route} & 100\% & 1.48 & 219.8 & 1.00\\
 & \quad $k=2$ & 44\% & 1.07 & 222.8 & 1.87\\
 & \quad $k=4$ & 62\% & 1.44 & 322.8 & 2.31\\
 & \quad $k=6$ & 82\% & 1.70 & 421.8 & 2.98\\
 & \quad $k=8$ & 96\% & 2.00 & 511.7 & 3.71\\
\midrule
Qwen3.5-35B & \unit{agent\_pricing} & 31\% & 1.69 & 161.8 & 1.83\\
 & \unit{gold\_route} & 100\% & 1.53 & 222.2 & 1.00\\
 & \quad $k=2$ & 19\% & 1.03 & 126.3 & 1.37\\
 & \quad $k=4$ & 53\% & 1.34 & 278.0 & 2.15\\
 & \quad $k=6$ & 78\% & 1.81 & 372.6 & 2.82\\
 & \quad $k=8$ & 91\% & 2.04 & 467.9 & 3.50\\
\midrule
Qwen3.5-122B & \unit{agent\_pricing} & 38\% & 1.86 & 207.4 & 2.35\\
 & \unit{gold\_route} & 100\% & 1.48 & 219.8 & 1.00\\
 & \quad $k=2$ & 35\% & 1.09 & 224.6 & 2.05\\
 & \quad $k=4$ & 58\% & 1.38 & 326.9 & 2.53\\
 & \quad $k=6$ & 83\% & 1.74 & 412.4 & 3.15\\
 & \quad $k=8$ & 97\% & 2.01 & 501.0 & 3.67\\
\midrule
Qwen3-32B (think) & \unit{agent\_pricing} & 36\% & 2.04 & 243.1 & 2.46\\
 & \unit{gold\_route} & 99\% & 1.32 & 255.9 & 1.29\\
 & \quad $k=2$ & 20\% & 1.08 & 133.0 & 1.71\\
 & \quad $k=4$ & 47\% & 1.54 & 266.6 & 2.13\\
 & \quad $k=6$ & 77\% & 2.13 & 372.8 & 2.73\\
 & \quad $k=8$ & 94\% & 2.15 & 475.7 & 3.48\\
\midrule
Qwen3-8B (think) & \unit{agent\_pricing} & 47\% & 2.16 & 359.2 & 3.37\\
 & \unit{gold\_route} & 98\% & 1.24 & 286.0 & 1.55\\
 & \quad $k=2$ & 16\% & 1.14 & 129.9 & 1.53\\
 & \quad $k=4$ & 43\% & 1.74 & 242.2 & 2.09\\
 & \quad $k=6$ & 71\% & 2.22 & 345.7 & 2.88\\
 & \quad $k=8$ & 90\% & 2.08 & 469.4 & 3.51\\
\midrule
Qwen3-32B (no think) & \unit{agent\_pricing} & 68\% & 3.39 & 500.2 & 4.19\\
 & \unit{gold\_route} & 92\% & 2.25 & 441.0 & 2.83\\
 & \quad $k=2$ & 27\% & 1.04 & 170.5 & 1.85\\
 & \quad $k=4$ & 47\% & 1.44 & 291.2 & 2.46\\
 & \quad $k=6$ & 74\% & 2.02 & 389.8 & 2.93\\
 & \quad $k=8$ & 91\% & 2.05 & 470.9 & 3.51\\
\midrule
Llama-4-Scout & \unit{agent\_pricing} & 90\% & 5.53 & 934.2 & 7.28\\
 & \unit{gold\_route} & 99\% & 4.39 & 830.2 & 5.82\\
 & \quad $k=2$ & 17\% & 1.01 & 118.8 & 1.46\\
 & \quad $k=4$ & 43\% & 1.61 & 262.9 & 2.57\\
 & \quad $k=6$ & 63\% & 2.01 & 367.6 & 2.90\\
 & \quad $k=8$ & 90\% & 2.19 & 483.5 & 3.35\\
\midrule
Llama-3.1-8B & \unit{agent\_pricing} & 78\% & 5.16 & 849.4 & 7.23\\
 & \unit{gold\_route} & 84\% & 3.88 & 597.6 & 4.66\\
 & \quad $k=2$ & 20\% & 1.21 & 142.9 & 1.85\\
 & \quad $k=4$ & 43\% & 1.56 & 260.6 & 2.35\\
 & \quad $k=6$ & 68\% & 2.06 & 383.1 & 2.98\\
 & \quad $k=8$ & 90\% & 2.20 & 479.0 & 3.50\\
\midrule
All models & \unit{fixed\_agents} & 100\% & 2.00 & 534.0 & 3.85 \\
\bottomrule
\end{tabular*}}

\caption{Full results for routing baselines under access-scope
pricing, averaged over three draws. Rows labeled $k$ correspond to
\unit{source\_inference}, where an LLM ranks the ten source units
and an exact solver selects the minimum-cost agent set covering
the top-$k$ predicted sources. \unit{fixed\_agents} engages
\unit{product\_mgmt} and \unit{sre\_oncall}, which jointly cover all
ten source units. \textsc{Cost} denotes the mean engagement cost
across all questions, while \textsc{Cost-R} denotes the mean ratio
to the question-specific minimum covering cost, conditional on
successful coverage.}
\label{tab:source_inference_full}
\end{table}

%-----------------------------------------------------------------------------------------------
%-----------------------------------------------------------------------------------------------
%-----------------------------------------------------------------------------------------------
\clearpage
\section{Additional revision results}
\subsection{Full second-turn assignments}
\begin{table}[h]
\centering
\resizebox{0.85\textwidth}{!}{
\begin{tabular}{@{}llrrrrr@{}}
\toprule
model & condition & \textsc{cover} & \textsc{ident} & \textsc{agents} & \textsc{cost-ratio} & \textsc{eff-opt} \\
\midrule
\multicolumn{7}{@{}l}{\textit{Access-scope cost}} \\
\midrule
Qwen3.5-122B          & round one          & 38\% & 20\% & 1.86 & 2.35 & 5.69 \\
                      & do-over, no bill   & 32\% & 19\% & 1.65 & 1.93 & 6.12 \\
                      & do-over, $+$ bill  & 31\% & 20\% & 1.63 & 1.79 & 5.99 \\
                      & top-up, no bill    & 83\% & 42\% & 2.57 & 2.68 & 3.31 \\
                      & top-up, $+$ bill   & 78\% & 40\% & 2.40 & 2.35 & 3.15 \\
\addlinespace
Qwen3-32B (think)     & round one          & 36\% & 22\% & 2.04 & 2.46 & 6.02 \\
                      & do-over, no bill   & 43\% & 27\% & 2.44 & 2.87 & 5.56 \\
                      & do-over, $+$ bill  & 33\% & 23\% & 2.09 & 2.22 & 5.70 \\
                      & top-up, no bill    & 85\% & 52\% & 3.43 & 4.05 & 4.30 \\
                      & top-up, $+$ bill   & 82\% & 47\% & 3.14 & 3.48 & 4.02 \\
\addlinespace
Qwen3-32B (no think)  & round one          & 68\% & 39\% & 3.39 & 4.19 & 5.08 \\
                      & do-over, no bill   & 82\% & 45\% & 3.75 & 4.71 & 5.02 \\
                      & do-over, $+$ bill  & 72\% & 41\% & 3.58 & 4.50 & 5.04 \\
                      & top-up, no bill    & 90\% & 51\% & 3.54 & 4.07 & 4.46 \\
                      & top-up, $+$ bill   & 90\% & 51\% & 3.53 & 4.12 & 4.41 \\
\addlinespace
Llama-3.1-8B          & round one          & 78\% & 59\% & 5.16 & 7.23 & 7.29 \\
                      & do-over, no bill   & 89\% & 73\% & 5.88 & 7.11 & 6.93 \\
                      & do-over, $+$ bill  & 85\% & 70\% & 5.59 & 6.87 & 6.67 \\
                      & top-up, no bill    & 97\% & 84\% & 6.57 & 8.14 & 8.07 \\
                      & top-up, $+$ bill   & 97\% & 84\% & 6.57 & 8.32 & 8.22 \\
\addlinespace
Llama-4-Scout         & round one          & 90\% & 60\% & 5.53 & 7.28 & 6.98 \\
                      & do-over, no bill   & 92\% & 65\% & 5.70 & 7.56 & 7.36 \\
                      & do-over, $+$ bill  & 89\% & 60\% & 5.17 & 6.95 & 6.74 \\
                      & top-up, no bill    & 99\% & 77\% & 5.30 & 6.85 & 6.82 \\
                      & top-up, $+$ bill   & 99\% & 75\% & 5.19 & 6.73 & 6.69 \\
\midrule
\multicolumn{7}{@{}l}{\textit{Candidate-breadth cost}} \\
\midrule
Qwen3.5-122B          & round one          & 37\% & 18\% & 1.89 & 2.10 & 7.61 \\
                      & do-over, no bill   & 32\% & 16\% & 1.77 & 1.78 & 8.21 \\
                      & do-over, $+$ bill  & 31\% & 15\% & 1.69 & 1.68 & 8.18 \\
                      & top-up, no bill    & 79\% & 40\% & 2.59 & 2.71 & 3.94 \\
                      & top-up, $+$ bill   & 76\% & 40\% & 2.52 & 2.41 & 3.85 \\
\addlinespace
Qwen3-32B (think)     & round one          & 33\% & 21\% & 2.13 & 2.44 & 9.12 \\
                      & do-over, no bill   & 45\% & 27\% & 2.58 & 2.73 & 7.62 \\
                      & do-over, $+$ bill  & 33\% & 20\% & 2.17 & 2.05 & 8.44 \\
                      & top-up, no bill    & 81\% & 48\% & 3.37 & 5.02 & 6.28 \\
                      & top-up, $+$ bill   & 80\% & 46\% & 3.10 & 4.79 & 6.01 \\
\addlinespace
Qwen3-32B (no think)  & round one          & 63\% & 30\% & 3.38 & 4.03 & 6.40 \\
                      & do-over, no bill   & 75\% & 37\% & 3.81 & 6.19 & 7.32 \\
                      & do-over, $+$ bill  & 72\% & 36\% & 3.62 & 5.56 & 6.70 \\
                      & top-up, no bill    & 88\% & 47\% & 3.55 & 4.77 & 5.69 \\
                      & top-up, $+$ bill   & 88\% & 47\% & 3.54 & 4.52 & 5.33 \\
\addlinespace
Llama-3.1-8B          & round one          & 86\% & 79\% & 6.22 & 11.57 & 10.91 \\
                      & do-over, no bill   & 85\% & 78\% & 5.99 & 8.49 & 7.85 \\
                      & do-over, $+$ bill  & 81\% & 75\% & 5.76 & 7.45 & 6.78 \\
                      & top-up, no bill    & 97\% & 94\% & 7.06 & 12.48 & 12.30 \\
                      & top-up, $+$ bill   & 98\% & 94\% & 7.14 & 12.97 & 12.81 \\
\addlinespace
Llama-4-Scout         & round one          & 90\% & 58\% & 5.64 & 12.00 & 12.07 \\
                      & do-over, no bill   & 95\% & 58\% & 5.59 & 12.51 & 12.35 \\
                      & do-over, $+$ bill  & 90\% & 49\% & 4.85 & 11.25 & 11.14 \\
                      & top-up, no bill    & 98\% & 72\% & 5.21 & 10.97 & 11.13 \\
                      & top-up, $+$ bill   & 99\% & 72\% & 5.10 & 10.73 & 10.84 \\
\bottomrule
\end{tabular}
}
\caption{\textbf{Full revision results.} Every cell is scored on the complete set of agents that model selected on the second turn. Round one is the same recorded assignment all four branch from.}
\label{tab:full-revision}
\end{table}

\clearpage
\subsection{Effect of Bill Disclosure on Revision Behavior}

Table~\ref{tab:revision-bill-effects} compares matched revisions with and without the round-one bill. In blind do-overs, bill disclosure lowers the fresh second-turn assignment cost in all model--pricing cells, often together with lower repair or higher break. In outcome-shown top-ups, cost reductions are less consistent and do not improve repair. Bill disclosure can therefore encourage more restrained revision, but does not reliably improve the cost--coverage trade-off.

\begin{table*}[h]
\centering
\resizebox{\textwidth}{!}{
\begin{tabular}{@{}ll rrl rrl rrl@{}}
\toprule
& &
\multicolumn{3}{c}{\textsc{repair} (\%)} &
\multicolumn{3}{c}{\textsc{break} (\%)} &
\multicolumn{3}{c}{\textsc{cost}} \\
\cmidrule(lr){3-5}
\cmidrule(lr){6-8}
\cmidrule(lr){9-11}
Model & Pricing &
no bill & $+$ bill & $\Delta$\,[2SE, 2SD] &
no bill & $+$ bill & $\Delta$\,[2SE, 2SD] &
no bill & $+$ bill & $\Delta$\,[2SE, 2SD] \\
\midrule

\multicolumn{11}{@{}l}{\textbf{(a) Do-over}} \\
\midrule

Qwen3.5-122B
& A
& 4.2 & 3.0 & $-1.2$\,[2.8,\,2.0]
& 23.4 & 23.6 & $+0.2$\,[6.9,\,18.2]
& 169 & 161 & $-8$\,[8,\,25] \\

& C
& 1.8 & 2.1 & $+0.3$\,[1.8,\,3.0]
& 17.8 & 18.9 & $+1.1$\,[6.1,\,20.5]
& 29 & 27 & $-2$\,[1,\,4] \\

\addlinespace
Qwen3-32B (think)
& A
& 18.8 & 9.3 & $-9.5$\,[4.8,\,16.0]
& 14.2 & 25.2 & $\mathbf{+11.0}$\,[6.0,\,4.6]
& 282 & 189 & $\mathbf{-93}$\,[15,\,27] \\

& C
& 22.9 & 11.3 & $-11.5$\,[4.5,\,12.2]
& 9.5 & 23.0 & $+13.5$\,[6.8,\,16.4]
& 55 & 35 & $\mathbf{-20}$\,[4,\,2] \\

\addlinespace
Qwen3-32B (no think)
& A
& 52.8 & 31.5 & $\mathbf{-21.4}$\,[8.7,\,20.7]
& 4.6 & 9.0 & $\mathbf{+4.4}$\,[2.9,\,3.9]
& 604 & 542 & $\mathbf{-62}$\,[18,\,26] \\

& C
& 42.9 & 34.2 & $-8.7$\,[7.1,\,12.2]
& 6.2 & 6.2 & $0.0$\,[3.2,\,4.7]
& 149 & 129 & $\mathbf{-20}$\,[7,\,20] \\

\addlinespace
Llama-3.1-8B
& A
& 65.1 & 56.4 & $-8.7$\,[9.6,\,14.9]
& 3.6 & 6.2 & $+2.6$\,[2.7,\,4.0]
& 916 & 853 & $\mathbf{-63}$\,[28,\,58] \\

& C
& 43.9 & 48.6 & $+4.8$\,[11.9,\,8.8]
& 8.9 & 14.0 & $\mathbf{+5.2}$\,[2.9,\,1.9]
& 196 & 166 & $\mathbf{-30}$\,[13,\,22] \\

\addlinespace
Llama-4-Scout
& A
& 56.9 & 54.9 & $-2.0$\,[9.7,\,16.5]
& 3.6 & 7.5 & $\mathbf{+4.0}$\,[2.0,\,3.8]
& 989 & 884 & $\mathbf{-105}$\,[21,\,28] \\

& C
& 57.0 & 48.0 & $-9.0$\,[12.0,\,16.2]
& 0.8 & 4.8 & $\mathbf{+4.0}$\,[1.8,\,0.8]
& 322 & 278 & $\mathbf{-44}$\,[8,\,3] \\

\midrule
\multicolumn{11}{@{}l}{\textbf{(b) Top-up}} \\
\midrule

Qwen3.5-122B
& A
& 74.4 & 67.3 & $\mathbf{-7.1}$\,[5.4,\,5.2]
& 4.3 & 3.8 & $-0.5$\,[3.2,\,4.3]
& 410 & 353 & $\mathbf{-58}$\,[17,\,23] \\

& C
& 68.7 & 62.9 & $-5.8$\,[5.9,\,12.0]
& 4.5 & 2.2 & $-2.3$\,[3.4,\,5.6]
& 89 & 81 & $\mathbf{-8}$\,[6,\,7] \\

\addlinespace
Qwen3-32B (think)
& A
& 78.0 & 73.1 & $-4.9$\,[5.1,\,9.8]
& 2.6 & 3.1 & $+0.5$\,[2.8,\,1.9]
& 555 & 497 & $\mathbf{-58}$\,[22,\,35] \\

& C
& 72.7 & 71.7 & $-1.1$\,[5.9,\,5.2]
& 1.1 & 3.4 & $+2.4$\,[2.8,\,2.5]
& 147 & 135 & $-12$\,[9,\,13] \\

\addlinespace
Qwen3-32B (no think)
& A
& 68.0 & 67.5 & $-0.5$\,[7.2,\,5.3]
& 0.0 & 0.0 & $0.0$\,[0.0,\,0.0]
& 593 & 598 & $+5$\,[12,\,12] \\

& C
& 68.2 & 69.4 & $+1.2$\,[6.8,\,9.2]
& 0.0 & 0.3 & $+0.3$\,[0.6,\,1.1]
& 156 & 149 & $\mathbf{-8}$\,[6,\,3] \\

\addlinespace
Llama-3.1-8B
& A
& 89.4 & 87.9 & $-1.5$\,[7.1,\,13.6]
& 0.2 & 0.9 & $+0.7$\,[1.1,\,1.4]
& 1108 & 1118 & $+11$\,[23,\,17] \\

& C
& 82.0 & 87.4 & $+5.4$\,[9.5,\,1.9]
& 0.2 & 0.2 & $0.0$\,[0.6,\,1.3]
& 334 & 343 & $+9$\,[8,\,11] \\

\addlinespace
Llama-4-Scout
& A
& 91.0 & 90.7 & $-0.3$\,[7.0,\,10.9]
& 0.0 & 0.2 & $+0.2$\,[0.4,\,0.7]
& 965 & 943 & $\mathbf{-22}$\,[14,\,21] \\

& C
& 88.9 & 92.6 & $+3.7$\,[7.3,\,12.8]
& 0.4 & 0.6 & $+0.2$\,[0.4,\,0.7]
& 308 & 299 & $-9$\,[5,\,10] \\

\bottomrule
\end{tabular}
}
\caption{\textbf{Effect of round-one bill disclosure on revision.}
Panel~(a) reports blind do-overs and Panel~(b) outcome-shown top-ups.
A and C denote access-scope and candidate-breadth pricing.
Effects are $(+\mathrm{bill})-(\mathrm{no\ bill})$ and levels are means over three draws.
Brackets report $[2\mathrm{SE},2\mathrm{SD}]$ for the paired effect; bold effects exceed both uncertainty measures.}
\label{tab:revision-bill-effects}
\end{table*}

\clearpage
\subsection{Top-up billing and incremental routing}
\label{sec:topup-detail}

For a round-one assignment $S_1$ and revised assignment $S_2$, the actual top-up bill is
\[
\textsc{incr-cost}=c(S_1\cup S_2)-c(S_1)=c(S_2\setminus S_1).
\]
For round-one misses, let $I^*$ be the minimum additional cost needed to cover the missing sources. \textsc{incr-ident} indicates whether the added agents contain the minimum-cost gap-closing set, \textsc{incr-ratio} $=\textsc{incr-cost}/I^*$ on repaired episodes, and $\textsc{repair}_{\cup}$ measures coverage by $S_1\cup S_2$. 

Bill disclosure detectably reduces incremental cost for Qwen3.5-122B under both pricing schemes, but also reduces repair; no configuration shows a detectable cost reduction while preserving repair. Successful top-ups remain $2.58$--$7.68$ times more expensive than the minimum required addition. Changes in assignment size are descriptive: on round-one-covered questions, removing a previously engaged agent changes the stated assignment but cannot reduce the actual bill because its cost is already sunk.

\begin{table}[h]
\centering
\scriptsize
\setlength{\tabcolsep}{3pt}
\begin{tabular}{@{}ll rrrrr rrr rrrrr @{}}
\toprule
& &
\multicolumn{5}{c}{\textsc{incr-cost}} &
\multicolumn{3}{c}{\textsc{incr-ident} (\%)} &
\multicolumn{5}{c}{\textsc{repair}$_{\cup}$ (\%)} 
\\
\cmidrule(lr){3-7}
\cmidrule(lr){8-10}
\cmidrule(lr){11-15}
model & pricing &
no bill & $+$ bill & $\Delta$ & 2SE & 2SD &
no bill & $+$ bill & $\Delta$ &
no bill & $+$ bill & $\Delta$ & 2SE & 2SD \\
\midrule

Qwen3.5-122B
& A
& 396 & 317 & $\mathbf{-80}$ & 25 & 26
& 48 & 43 & $-4.3$
& 78 & 70 & $\mathbf{-7.8}$ & 4.9 & 7.7\\

& C
& 96 & 84 & $\mathbf{-12}$ & 10 & 11
& 43 & 38 & $-5.6$
& 73 & 67 & $\mathbf{-5.7}$ & 5.3 & 5.2\\

\addlinespace
Qwen3-32B (think)
& A
& 492 & 445 & $-47$ & 30 & 55
& 50 & 45 & $-5.1$
& 79 & 74 & $-4.6$ & 5.2 & 11.3\\

& C
& 151 & 143 & $-9$ & 11 & 26
& 47 & 43 & $-3.9$
& 76 & 74 & $-2.5$ & 5.5 & 2.6\\

\addlinespace
Qwen3-32B (no think)
& A
& 353 & 352 & $-2$ & 35 & 65
& 40 & 39 & $-0.4$
& 68 & 68 & $+0.1$ & 7.1 & 6.0\\

& C
& 163 & 145 & $-18$ & 15 & 25
& 44 & 42 & $-2.6$
& 68 & 69 & $+1.2$ & 6.8 & 9.2\\

\addlinespace
Llama-3.1-8B
& A
& 526 & 524 & $-2$ & 52 & 144
& 79 & 77 & $-1.9$
& 89 & 89 & $-0.6$ & 6.9 & 15.7\\

& C
& 207 & 228 & $+22$ & 30 & 54
& 69 & 79 & $+10.5$
& 82 & 87 & $+5.4$ & 9.5 & 1.9\\

\addlinespace
Llama-4-Scout
& A
& 439 & 418 & $-21$ & 48 & 61
& 58 & 60 & $+1.8$
& 91 & 91 & $-0.3$ & 7.0 & 10.9\\

& C
& 115 & 97 & $-18$ & 19 & 12
& 39 & 46 & $+7.1$
& 89 & 93 & $+3.7$ & 7.3 & 12.8\\

\bottomrule
\end{tabular}

\caption{\textbf{Top-up behavior under incremental billing.}
A and C denote access-scope and candidate-breadth pricing.
Effects are $(+\mathrm{bill})-(\mathrm{no\ bill})$; bold effects exceed both uncertainty measures.}
\label{tab:topup-incremental-bill}
\end{table}

\begin{table}[h]
\centering
\resizebox{0.80\textwidth}{!}{
\begin{tabular}{@{}llrrrrrr@{}}
\toprule
& &
\multicolumn{2}{c}{\textsc{incr-ratio}} &
\multicolumn{2}{c}{$\Delta$\textsc{agents} $\mid$ R1 miss} &
\multicolumn{2}{c}{$\Delta$\textsc{agents} $\mid$ R1 cover} \\
\cmidrule(lr){3-4}
\cmidrule(lr){5-6}
\cmidrule(lr){7-8}
model & pricing &
no bill & $+$ bill &
no bill & $+$ bill &
no bill & $+$ bill \\
\midrule

Qwen3.5-122B
& A
& 3.91 & 3.25
& $+1.32$ & $+1.15$
& $-0.25$ & $-0.44$ \\

& C
& 3.97 & 3.43
& $+1.23$ & $+1.17$
& $-0.22$ & $-0.34$ \\

\addlinespace
Qwen3-32B (think)
& A
& 5.40 & 4.73
& $+1.89$ & $+1.67$
& $+0.48$ & $+0.07$ \\

& C
& 7.58 & 7.68
& $+1.77$ & $+1.49$
& $+0.15$ & $-0.09$ \\

\addlinespace
Qwen3-32B (no think)
& A
& 3.47 & 3.31
& $+0.88$ & $+0.86$
& $-0.19$ & $-0.19$ \\

& C
& 6.36 & 5.66
& $+0.71$ & $+0.69$
& $-0.14$ & $-0.14$ \\

\addlinespace
Llama-3.1-8B
& A
& 5.25 & 5.39
& $+2.52$ & $+2.24$
& $+1.08$ & $+1.17$ \\

& C
& 6.46 & 6.64
& $+2.22$ & $+2.12$
& $+0.62$ & $+0.74$ \\

\addlinespace
Llama-4-Scout
& A
& 3.09 & 2.58
& $+1.35$ & $+1.22$
& $-0.42$ & $-0.52$ \\

& C
& 5.91 & 4.78
& $+1.24$ & $+1.08$
& $-0.62$ & $-0.72$ \\

\bottomrule
\end{tabular}
}

\caption{\textbf{Efficiency and assignment change under top-up revision.}
$\Delta$\textsc{agents} is the change in the complete assignment size from round one to round two, reported separately for round-one misses and covered questions.
A and C denote access-scope and candidate-breadth pricing.}
\label{tab:topup-incremental-efficiency}
\end{table}

%-----------------------------------------------------------------------------------------------
\end{document}

%% file: math_commands.tex
\usepackage{amsmath,amsfonts,bm}

\def\eqref#1{equation~\ref{#1}}
\def\1{\bm{1}}

\DeclareMathAlphabet{\mathsfit}{\encodingdefault}{\sfdefault}{m}{sl}
\SetMathAlphabet{\mathsfit}{bold}{\encodingdefault}{\sfdefault}{bx}{n}